\documentclass{article}

\usepackage[verbose=true,letterpaper]{geometry}
  \newgeometry{
    textheight=9in,
    textwidth=5.5in,
    top=1in,
    headheight=12pt,
    headsep=25pt,
    footskip=30pt
  }

\renewcommand{\sfdefault}{phv}

\usepackage{parskip}

\PassOptionsToPackage{numbers}{natbib}
\usepackage{natbib}
\PassOptionsToPackage{dvipsnames}{xcolor}

\usepackage[T1]{fontenc}

\usepackage{amsmath,amsfonts,bm}

\def\eqref#1{equation~\ref{#1}}

\def\1{\bm{1}}

\DeclareMathAlphabet{\mathsfit}{\encodingdefault}{\sfdefault}{m}{sl}
\SetMathAlphabet{\mathsfit}{bold}{\encodingdefault}{\sfdefault}{bx}{n}

\usepackage{amssymb}
\usepackage{xcolor}
\usepackage{hyperref}
\hypersetup{
  colorlinks=true,
  linkcolor=MidnightBlue,
  citecolor=MidnightBlue,
  urlcolor=MidnightBlue,
}
\usepackage{url}
\usepackage{graphicx}
\usepackage{fontawesome5}
\usepackage{booktabs}
\usepackage{multirow}
\usepackage{subcaption}
\usepackage{listings}
\usepackage{upquote}
\usepackage{tikz}
\usetikzlibrary{arrows.meta}
\usepackage[capitalize,noabbrev]{cleveref}

\lstdefinestyle{drasp}{
  basicstyle=\ttfamily\scriptsize, columns=fullflexible, keepspaces=true, upquote=true,
  frame=single, framerule=0.3pt, rulecolor=\color{black!30}, xleftmargin=2pt, xrightmargin=2pt,
  aboveskip=4pt, belowskip=4pt, showstringspaces=false,
  commentstyle=\color{black!55}, morecomment=[l]{\#}}
\newcommand{\drasp}{D-RASP}
\newcommand{\sel}[3]{\texttt{select(q=#1, k=#2, \textquotesingle{}#3\textquotesingle)}}

\title{\textbf{Understanding Transformer Training Dynamics \\via Decompilation}}

\author{%
  Michael Y. Hu\\[0.25em]
  \normalsize New York University\\[0.15em]
  \normalsize \texttt{\href{mailto:michael.hu@nyu.edu}{michael.hu@nyu.edu}}%
}
\date{}

\newcommand{\pdeclink}[2]{\href{https://github.com/michahu/pdec#1}{#2}}
\AddToHook{env/abstract/after}{%
  \par{\centering
    \pdeclink{}{%
      \raisebox{-0.12em}{\large\faGithub}\hspace{0.4em}\texttt{github.com/michahu/pdec}}\par}%
}

\begin{document}

\maketitle
\bibliographystyle{plainnat}

\providecommand{\pdeclink}[2]{#2}
\begin{abstract}
Training data interventions, such as adding new datasets or changing data mixtures, are typically judged by loss curves,
which show how quickly a model improves but not what changes inside the model.
Comparing circuits across training runs, architectures, and model sizes is difficult because different parts of the models can perform the same computation.
In this work, we decompile transformers into executable programs to track and compare learned mechanisms across training.
We prune models into sparse RASP-like circuits and match their attention heads to a library of simple Python functions that specify the positions where each head attends.
Across formal-language pre-pretraining, synthetic and natural-language data mixing, and five model sizes (70M--1.4B parameters), we find that the circuits we study are
\emph{conserved} up to attention head permutations and small program rewrites. Data
interventions primarily change when and how strongly these circuits form, with earlier formation tracking the points where loss
and accuracy diverge between runs. Decompiling weights into programs lets us compare training recipes by
specific mechanisms arising in language models, not just the losses they reach.
\end{abstract}

\section{Introduction}
\label{sec:intro}

Training data interventions, such as pre-pretraining on formal languages
\citep{papadimitriou2020learning,hu2025circuits} or optimizing data mixtures
\citep{xie2023doremi,chen2023skillit,chen2026olmix}, can lower language model loss and improve downstream accuracy.
Yet loss curves do not describe what actually changes inside the model. Does a better training recipe lead a model to
learn a qualitatively different algorithm, or to acquire the same algorithm sooner? Answering this question bridges
mechanistic interpretability and training dynamics
\citep{olsson2022context,nanda2023progress,chen2024sudden,tigges2024llm}, and requires describing learned mechanisms
in a form that is both faithful to the model and comparable across checkpoints, training recipes, architectures, and
scales. Even faithful circuit graphs can be hard to compare across models. Attention heads permute across runs
and model sizes \citep{tigges2024llm}, and circuits can differ in surface form even when they implement the same
computation.

In this work, we use \textbf{executable programs} as a shared description to test whether training data and scale
change which circuits arise in models and when. We build on two complementary lines of work:
\citet{huang2026decompiling} rewrite transformers into sparse, causally pruned programs in \drasp{} (a dialect of
RASP; \citealt{weiss2021thinking}) on small algorithmic models, while \citet{hayes2026explaining} explain
attention heads in pretrained language models with LLM agent-synthesized Python.

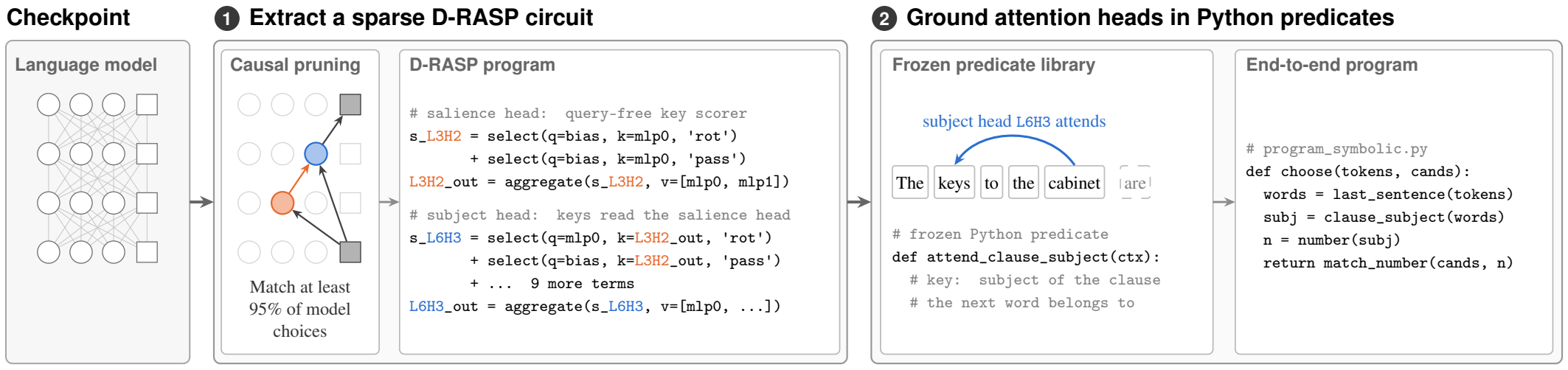
\begin{figure}[t]
\centering
\resizebox{\linewidth}{!}{
\definecolor{pipeorange}{HTML}{E8692C}
\definecolor{pipeblue}{HTML}{2A6FD1}
\newcommand{\pso}[1]{\textcolor{pipeorange}{#1}}%
\newcommand{\psb}[1]{\textcolor{pipeblue}{#1}}%
\newcommand{\pcm}[1]{\textcolor{black!50}{#1}}%
\begin{tikzpicture}[x=1cm, y=1cm, >={Stealth[length=1.5mm, width=1.3mm]},
  stage/.style={draw=black!40, line width=0.5pt, rounded corners=2pt, fill=black!2},
  panel/.style={draw=black!28, line width=0.38pt, rounded corners=1.5pt, fill=white},
  plainpanel/.style={draw=black!35, line width=0.45pt, rounded corners=2pt, fill=black!3},
  title/.style={font=\sffamily\bfseries\scriptsize, anchor=base west, inner sep=0pt},
  sublabel/.style={font=\sffamily\bfseries\fontsize{5.5}{6.2}\selectfont, text=black!60, anchor=north west, inner sep=0pt},
  badge/.style={circle, fill=black!78, text=white, font=\sffamily\bfseries\fontsize{5.5}{6}\selectfont,
                inner sep=0pt, minimum size=2.7mm, anchor=base west},
  code/.style={font=\fontsize{5.5}{7.0}\selectfont\ttfamily, anchor=north west, align=left, inner sep=0pt},
  note/.style={font=\fontsize{5.5}{6.8}\selectfont, align=left, inner sep=0pt, text=black!80},
  head/.style={circle, draw=black!55, line width=0.3pt, minimum size=2.4mm, inner sep=0pt, fill=white},
  mlp/.style={rectangle, draw=black!55, line width=0.3pt, minimum size=2.2mm, inner sep=0pt, fill=white},
  tok/.style={font=\fontsize{5.5}{6.4}\selectfont, inner xsep=1.2pt, inner ysep=1.5pt, draw=black!25, fill=white,
              rounded corners=0.8pt, anchor=base west, text height=1.25ex, text depth=0.3ex},
  flow/.style={->, line width=0.9pt, draw=black!60},
  subflow/.style={->, line width=0.65pt, draw=black!45, >={Stealth[length=1.2mm, width=1.0mm]}},
  kept/.style={->, line width=0.5pt, draw=black!75, >={Stealth[length=1.1mm, width=0.9mm]}},
]

\def\ptop{0}\def\pbot{-3.48}
\draw[plainpanel] (-0.36, \ptop) rectangle (1.62, \pbot);
\draw[stage] (1.88, \ptop) rectangle (8.70, \pbot);
\draw[panel] (1.96, -0.10) rectangle (3.66, -3.38);
\draw[panel] (3.88, -0.10) rectangle (8.62, -3.38);
\draw[stage] (8.96, \ptop) rectangle (16.40, \pbot);
\draw[panel] (9.06, -0.10) rectangle (12.64, -3.38);
\draw[panel] (12.88, -0.10) rectangle (16.30, -3.38);

\draw[flow] (1.62, -1.74) -- (1.88, -1.74);
\draw[subflow] (3.66, -1.74) -- (3.88, -1.74);
\draw[flow] (8.70, -1.74) -- (8.96, -1.74);
\draw[subflow] (12.64, -1.74) -- (12.88, -1.74);

\node[title] at (-0.36, 0.17) {Checkpoint};
\foreach \x/\n/\t in {1.88/1/{Extract a sparse D-RASP circuit}, 8.96/2/{Ground attention heads in Python predicates}} {
  \node[badge] (b) at (\x, 0.17) {\n};
  \node[title] at ([xshift=2.5pt]b.base east) {\t};
}

\node[sublabel] at (-0.27, -0.18) {Language model};
\begin{scope}[xshift=-0.18cm]
\foreach \r/\y in {1/-2.28, 2/-1.75, 3/-1.22, 4/-0.69} {
  \foreach \c/\x in {1/0.28, 2/0.63, 3/0.98} \coordinate (a-\r-\c) at (\x, \y);
  \coordinate (a-\r-4) at (1.34, \y);
}
\foreach \r/\s in {1/2, 2/3, 3/4} \foreach \c in {1,...,4} \foreach \d in {1,...,4}
  \draw[black!22, line width=0.2pt] (a-\r-\c) -- (a-\s-\d);
\foreach \r in {1,...,4} {
  \foreach \c in {1,...,3} \node[head] at (a-\r-\c) {};
  \node[mlp] at (a-\r-4) {};
}
\end{scope}

\begin{scope}[xshift=1.96cm]
\node[sublabel] at (0.09, -0.18) {Causal pruning};
\foreach \r/\y in {1/-2.28, 2/-1.75, 3/-1.22, 4/-0.69} {
  \foreach \c/\x in {1/0.30, 2/0.66, 3/1.02} \node[head, draw=black!16] (g-\r-\c) at (\x, \y) {};
  \node[mlp, draw=black!16] (g-\r-4) at (1.39, \y) {};
}
\node[mlp, draw=black!75, fill=black!30] at (g-1-4) {};
\node[mlp, draw=black!75, fill=black!30] at (g-4-4) {};
\node[head, draw=pipeorange, fill=pipeorange!45, line width=0.5pt] at (g-2-2) {};
\node[head, draw=pipeblue, fill=pipeblue!40, line width=0.5pt] at (g-3-3) {};
\draw[kept] (g-1-4) -- (g-2-2);
\draw[kept] (g-1-4) -- (g-3-3);
\draw[kept, draw=pipeorange] (g-2-2) -- (g-3-3);
\draw[kept] (g-3-3) -- (g-4-4);
\node[note, align=center] at (0.85, -2.89) {Match at least\\95\% of model\\choices};
\end{scope}

\node[sublabel] at (3.98, -0.18) {D-RASP program};
\node[code] at (3.98, -0.72) {%
\pcm{\# salience head: query-free key scorer}\\
s\_\pso{L3H2} = select(q=bias, k=mlp0, \textquotesingle{}rot\textquotesingle)\\
~~~~~~~+ select(q=bias, k=mlp0, \textquotesingle{}pass\textquotesingle)\\
\pso{L3H2}\_out = aggregate(s\_\pso{L3H2}, v=[mlp0, mlp1])\\[3.2pt]
\pcm{\# subject head: keys read the salience head}\\
s\_\psb{L6H3} = select(q=mlp0, k=\pso{L3H2}\_out, \textquotesingle{}rot\textquotesingle)\\
~~~~~~~+ select(q=bias, k=\pso{L3H2}\_out, \textquotesingle{}pass\textquotesingle)\\
~~~~~~~+ ... 9 more terms\\
\psb{L6H3}\_out = aggregate(s\_\psb{L6H3}, v=[mlp0, ...])};

\node[sublabel] at (9.18, -0.18) {Frozen predicate library};
\node[tok] (t1) at (9.18, -1.60) {The};
\node[tok] (t2) at ([xshift=1.5pt]t1.base east) {keys};
\node[tok] (t3) at ([xshift=1.5pt]t2.base east) {to};
\node[tok] (t4) at ([xshift=1.5pt]t3.base east) {the};
\node[tok] (t5) at ([xshift=1.5pt]t4.base east) {cabinet};
\node[tok, draw=black!25, dashed, text=black!50] (t6) at ([xshift=4.5pt]t5.base east) {are};
\draw[->, draw=pipeblue, line width=0.7pt, >={Stealth[length=1.2mm, width=1.0mm]}]
  (t5.north) to[out=125, in=55] (t2.north);
\path (t2.north) -- (t5.north) node[midway, yshift=13pt, font=\fontsize{5.5}{6}\selectfont, text=pipeblue, inner sep=0pt]
  {subject head \texttt{L6H3} attends};
\node[code] at (9.18, -2.02) {%
\pcm{\# frozen Python predicate}\\
def attend\_clause\_subject(ctx):\\
~~\pcm{\# key: subject of the clause}\\
~~\pcm{\# the next word belongs to}};

\node[sublabel] at (12.99, -0.18) {End-to-end program};
\node[code] at (12.99, -1.10) {%
\pcm{\# program\_symbolic.py}\\
def choose(tokens, cands):\\
~~words = last\_sentence(tokens)\\
~~subj = clause\_subject(words)\\
~~n = number(subj)\\
~~return match\_number(cands, n)};
\end{tikzpicture}%
}
\caption{\textbf{Decompiling a subject--verb agreement circuit.}
In the extracted \drasp{} circuit, the subject head (blue) uses the output of the salience head
(orange) to score each token. We test whether a Python predicate that directs attention to the
subject of the upcoming verb (here, ``keys'') preserves the model's verb choices (\cref{sec:method}).}
\label{fig:pipeline}
\end{figure}

Here, we combine these approaches across architectures and model sizes. We first prune a checkpoint into a sparse \drasp{}
circuit that shows which components feed into one another (\cref{fig:pipeline,sec:method}). To describe what each head
computes, we match attention heads to executable Python \emph{predicates}: short
functions over the input tokens that specify which earlier positions a head attends to, such as the previous token
or the subject of the sentence.
We collect these predicates into a shared library that we keep fixed during evaluation on held-out models, allowing the same behavioral roles to be compared across runs, architectures, and
scales. 
Finally, we compare each program's predictions with those of the original model and check whether the same connections recur more often than in \textit{matched controls, such as random heads at comparable depths}.

\suppressfloats[t]

Across three settings covering data interventions and model scale, we find a consistent pattern: the circuits we
study are conserved across distribution shifts, architectures, and scales. Training data primarily change
when and how strongly circuits form. Models pre-pretrained on Shuffle-Dyck learn the same induction
circuit as models trained on English alone. They learn it sooner even when we transfer only
the MLPs and reset all attention heads (\cref{sec:ppt}). Data mixing algorithms on both  synthetic reasoning and natural-language pretraining build the same lookup and agreement mechanisms as uniform data mixing, but form them
earlier alongside their gains in accuracy and perplexity (\cref{sec:mixing}).

To test whether the agreement circuit also persists as models grow, we compare five Pythia models
trained on the same data in the same order \citep{biderman2023pythia}. We identify four roles
in the agreement circuit that recur in the same relative order across layers. This pattern holds
even at 70M and 1.4B parameters, the two sizes we held out when developing our predicates.
For two of these roles, simple rewrites
of the \drasp{} programs reveal how heads in different models carry out the same computation
(\cref{sec:pythia}). Together, these results suggest that \textbf{the same circuits can emerge
across training recipes and model sizes, but data interventions can help models
learn these circuits sooner.}

\section{Method}
\label{sec:method}

Identifying every circuit in a language model is impractical. We focus on tasks where we can
specify which earlier tokens contain information relevant to the model's prediction.
For \emph{induction} (\cref{sec:ppt}), the model can predict the next token by looking up
what followed an earlier occurrence of the current token. We also study how models find
the clause defining a variable (\cref{sec:lego}) and the subject that determines a verb's
number (\cref{sec:olmix,sec:pythia}). In each case, we ask how the model finds this
information, which components it uses, and when during training it learns to do so.

We use subject--verb agreement (SVA) as our motivating example. For each prompt, the
singular and plural forms of the same verb give us a \emph{minimal pair} of continuations.
Only one agrees with the subject (\cref{app:hparams-eval}).
Consider ``is'' and ``are'' after \textbf{``The keys to the cabinet \ldots''}
The subject ``keys'' is plural, but the noun closest to the verb, ``cabinet'', is singular.
Two models can both prefer ``are'' and still arrive at that choice in different ways.

We follow this example through \cref{fig:pipeline} and the rest of this section. We first prune the model to isolate a small circuit that reproduces the
model's choices (\S \ref{sec:extract}). We then write and test Python functions that describe where its heads attend (\cref{sec:programs}).

\subsection{Extracting a task-specific circuit}
\label{sec:extract}

\paragraph{Reading a \drasp{} program.}
\drasp{} \citep{huang2026decompiling} is a dialect of RASP \citep{weiss2021thinking} that expresses a
transformer circuit as a program. \textbf{Every \drasp{} excerpt in this paper comes from a program
we recovered by pruning a trained language model.} For readability, we sometimes rename
variables and group or omit terms. \Cref{app:program} gives the full program for a toy model from \S \ref{sec:lego}.

For each attention head, \drasp{} shows which earlier heads and feedforward
networks (MLPs) supply the inputs to two operations. The \emph{selector} scores the positions the head
can attend to. The \emph{aggregation} uses the resulting attention weights to average the values at those
positions. Here is an excerpt for head~3 in layer~6 (\texttt{L6H3}) from the agreement circuit in
\cref{fig:pipeline}.
\begin{lstlisting}
s_L6H3 = ( select(q=mlp0, k=L3H2_out, 'rot') + ... )
L6H3_out = aggregate(s_L6H3, v=[mlp0, mlp1, mlp2, mlp4])
\end{lstlisting}
To score the word ``keys'', \texttt{L6H3} adds the contributions of the \texttt{select} terms.
The first \texttt{select} compares a query (\texttt{q}) from the layer-0 MLP at the last prompt position, ``cabinet'',
with a key (\texttt{k}) from an earlier head, \texttt{L3H2}, at ``keys''. This term accounts for the
distance between the two positions (\texttt{'rot'}).
After scoring each position, \texttt{L6H3} converts the scores to attention weights and averages the values
(\texttt{v}) on the last line. Thus \texttt{L3H2} helps determine where
\texttt{L6H3} looks, while the MLPs supply what \texttt{L6H3} retrieves.

\paragraph{Removing connections.}
To achieve a sparse circuit like the one depicted above, we prune the model.
In the full model, attention heads and MLPs add their outputs at each token position to a shared vector,
the residual stream. To isolate the contribution of each component to the residual stream, we
give each connection a mask. Masking a connection replaces the source's output along that connection with
a learned constant \citep{li2024optimal}, removing the information it carries about the prompt.

Following \citet{huang2026decompiling}, we optimize the masks and constants to keep the circuit's predictions
close to the model's while penalizing the number of connections retained over three pruning passes. We illustrate the three passes
with separate edits to the excerpt above.
\begin{lstlisting}
# Pass 1. Mask both the query and value inputs from mlp0 to L6H3.
m = mask(mlp0)
s_L6H3   = select(q=m, k=L3H2_out, 'rot') + ...
L6H3_out = aggregate(s_L6H3, v=[m, mlp1, mlp2, mlp4])

# Pass 2. Mask the part of L6H3_out that comes from averaging mlp0.
s_L6H3   = select(q=mlp0, k=L3H2_out, 'rot') + ...
L6H3_out = ( mask(aggregate(s_L6H3, v=[mlp0]))
           + aggregate(s_L6H3, v=[mlp1, mlp2, mlp4]) )

# Pass 3. Mask only the first query-key term.
s_L6H3   = ( mask(select(q=mlp0, k=L3H2_out, 'rot'))
           + select(q=bias, k=L3H2_out, 'pass') + ... )
L6H3_out = aggregate(s_L6H3, v=[mlp0, mlp1, mlp2, mlp4])
\end{lstlisting}

The first pruning pass narrows the set of earlier components each head reads from. In our agreement
circuit example, \texttt{L6H3} retains \texttt{L3H2} as an input to its keys. The second pass identifies
which parts of a head's output later components use. For \texttt{L6H3}, the surviving values come
from four MLPs in layers~0, 1, 2, and~4. The third pass identifies which query and key sources
interact. One surviving term in \texttt{L6H3} pairs a query from \texttt{mlp0} with a key
from \texttt{L3H2}. Thus, we arrive at a minimal \drasp{} circuit for an attention head.

At each checkpoint, we measure how accurately a candidate circuit $F$ reproduces the choices of
the original model $M$. For each of $N$ held-out prompts $x_i$, let $\hat y_F(x_i)$ and $\hat y_M(x_i)$
denote which of the two continuations the circuit and the model prefer, respectively. The circuit's
accuracy is the fraction of prompts on which they agree,
\[
  \operatorname{Accuracy}(F,M) = \frac{1}{N}\sum_{i=1}^{N}
  \mbox{\textbf{1}}\!\left[\hat y_F(x_i) = \hat y_M(x_i)\right].
\]
If the model incorrectly prefers ``is'' after ``The keys to the cabinet,'' a faithfully isolated
circuit should reproduce this error.
We minimize the KL divergence from the model's distribution over the two answers to the circuit's,
plus a penalty on the expected number of edges. We vary the penalty and keep the sparsest circuit
that reaches 95\% accuracy, or the most accurate circuit if none does.
\Cref{app:hparams-pipeline} details the pruning procedure and
our adaptations from \citet{huang2026decompiling} for Pythia and OLMo.

\subsection{Explaining and verifying attention heads}
\label{sec:programs}

\paragraph{Proposing a rule.}
Following \citet{hayes2026explaining}, we use an LLM agent (Claude Opus 5.5) to propose Python
predicates, functions that mark the positions a head should attend to. For \texttt{L6H3},
the agreement controller predicate (\pdeclink{/blob/main/pdec/concepts.py}{\texttt{attend\_clause\_subject}})
marks the subject of the upcoming verb (``keys'' in our example).
We develop a shared library of predicates on a subset of models and freeze their definitions
before testing on held-out models or scales. This limits the risk that the LLM tailors a rule to a published
circuit it recalls \citep{haklay2026pitfalls}.

\paragraph{Testing the rule in the model.} We consider a predicate valid if it reliably substitutes for the attention head on a set of prompts.
A predicate tells us where a head should attend. In a prompt $x$, let $i$ be the position
the head attends from and $j \leq i$ a position it can attend to. The predicate $p(x,i,j)$
returns 1 if it selects $j$ and 0 otherwise. In our example, when $i$ is the position of
``cabinet'', the predicate selects the position of ``keys''.

To predict how strongly the head attends to each position, we fit two nonnegative weights $w=(w_p,w_0)$. We assign
each selected position a score of $w_p$ and all other positions a score of zero. Position~0
often receives attention regardless of content \citep{xiao2024efficient}, so we give position~0 an additional $w_0$ whether or not the predicate
selects it. Applying a softmax to these scores gives the
predicted attention distribution $Q_w$. We minimize $\mathcal L(w)$, the mean KL divergence
from the head's observed attention distribution $P$ to $Q_w$ over the set $\mathcal R$ of
scored $(x,i)$ pairs. We fit each head and task separately in the circuit and the original
model (\cref{app:hparams-pipeline}).
\[
\begin{aligned}
  Q_w(\cdot\mid x,i)
    &= \operatorname{softmax}_{0\leq j\leq i}
       \bigl(w_p\,p(x,i,j) + w_0\,\mathbf{1}[j=0]\bigr),\\
  \mathcal L(w)
    &= \frac{1}{|\mathcal R|}\sum_{(x,i)\in\mathcal R}
       D_{\mathrm{KL}}\!\left(P(\cdot\mid x,i)\,\Vert\,Q_w(\cdot\mid x,i)\right).
\end{aligned}
\]

Let $F$ be the model or circuit being tested and $F^{h\leftarrow p}$ the result
of replacing head $h$'s attention pattern with the
one computed from predicate $p$ using the fitted weights. The \emph{substitution cost} is the drop in
accuracy,
\[
  \operatorname{Cost}_{\mathrm{sub}}(F,h,p)
  = \operatorname{Accuracy}(F,M) - \operatorname{Accuracy}(F^{h\leftarrow p},M).
\]
Both scores use the same prompts and the same unmodified model $M$ as the reference.
We use a fixed tolerance of $0.02$ (two percentage points). On the $256$ held-out prompts per template
or benchmark task, this allows at most five fewer matches after substitution. A predicate is valid if its cost stays within this tolerance and its fitted weight is positive.

\section{Pre-pretraining}
\label{sec:ppt}

Before pretraining on English, we briefly train the model on a formal language
\citep{hu2025circuits}. We call this step pre-pretraining.
We use Shuffle-Dyck, where each bracket type balances independently, so pairs can
cross as in \texttt{([)]}.
Models pre-pretrained on Shuffle-Dyck learn the same induction circuit as models trained
on English alone, but they learn it sooner. Given ``red blue green red blue'', the circuit
predicts ``green'' by copying the word that followed the first ``blue''
\citep{olsson2022context}.

Following \citet{jiang2026procedural}, we vary which parameters we transfer when we
switch to English. Transferring only the MLPs and resetting every attention head yields
larger early gains in both induction and language modeling than transferring all parameters.

\paragraph{Setup.}
We train Pythia-160m for 500 steps on Shuffle-Dyck and then for 10{,}000 steps on
English text from C4 \citep{raffel2020exploring}.
At the switch to C4, we keep all parameters (full), all except the embeddings (blocks), or
only the MLPs (MLPs only). Two controls either skip pre-pretraining (C4 only)
or replace Shuffle-Dyck with random tokens. We use the same three seeds in each condition
(\cref{app:ppt}).

Since induction heads have a known attention pattern, we can identify them directly
and use pruning (\cref{sec:extract}) to recover the circuits that implement induction.
In \cref{sec:mixing,sec:pythia}, we use the Python predicates of \cref{sec:programs}
to identify the roles of individual heads in the LEGO and agreement circuits.


\begin{figure}[t]
\centering
\begin{subfigure}{\linewidth}
  \centering
  \includegraphics[width=0.49\linewidth]{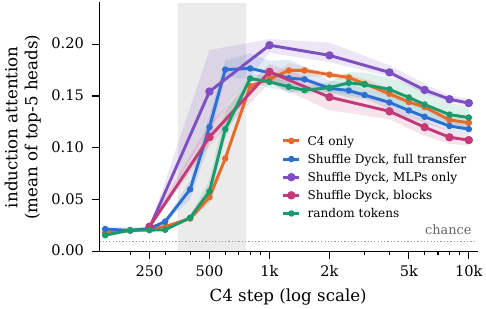}\hfill
  \includegraphics[width=0.49\linewidth]{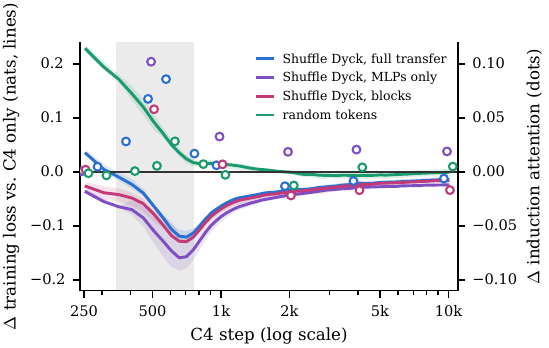}
  \caption{Both plots shade steps 350--750. The left plot shows induction attention on held-out C4 text.
  The right plot shows how training loss (lines, left axis) and induction attention
  (dots, right axis) differ from the C4-only run with the same seed. Bands span the
  range across three seeds.}
  \label{fig:ppt-dynamics}
\end{subfigure}

\medskip
\begin{subfigure}{\linewidth}
\begin{lstlisting}
# Induction: copy the token following an earlier match
# MLPs only                                     # C4 only
m1 = mlp0(token)                                m1 = mlp0(token)
s = select(q=bias, k=bias, 'rot')               s = select(q=bias, k=bias, 'rot')
L1H7_out = aggregate(s, v=[m1])                 L3H9_out = aggregate(s, v=[m1])

s = select(q=m1, k=L1H7_out, 'pass')            s = select(q=m1, k=L3H9_out, 'pass')
L4H1_out = aggregate(s, v=[m1, mlp1])           L6H11_out = aggregate(s, v=[m1])
\end{lstlisting}
  \caption{Induction circuits at C4 step~2{,}000 for MLPs-only transfer (left) and C4 only
  (right), both with seed~0. In both models, a previous-token head supplies the keys
  for an induction head that matches tokens by content alone
  (\texttt{\textquotesingle{}pass\textquotesingle}). The match occurs in layer~4 on
  the left and layer~6 on the right.}
  \label{lst:ppt}
\end{subfigure}
\caption{\textbf{Pre-pretraining helps models learn the same induction circuit sooner.}}
\label{fig:ppt}
\end{figure}

\paragraph{Induction heads form earlier in all three Shuffle-Dyck conditions.}
To track when induction heads form, we measure
how much attention each head pays to tokens that followed earlier occurrences of the
current token in held-out C4 text. Several heads can do this in parallel, so we average
over the five highest-scoring heads at each checkpoint (\cref{fig:ppt-dynamics}).

At C4 training step~250, induction attention is similar across all five conditions.
By step~500, all nine Shuffle-Dyck runs have higher induction attention than the C4-only
run with the same seed. Induction attention averages 11--15\% across the three transfer
conditions, compared with 5\% for C4 only and 6\% for random tokens. With full transfer,
it reaches 18\% by step~600. C4 only reaches 16\% about 200 steps later.

The runs with the largest lead in induction attention at step~500 also tend to have the
lowest held-out loss relative to C4 only ($r=-0.72$, \cref{app:ppt}).
The gap in training loss peaks at steps~650--700, at $0.12$--$0.13$ nats for full
and blocks transfer and $0.16$ nats for MLPs only.
The gap narrows as induction attention in the C4-only models catches up.

\paragraph{All five conditions learn the same induction circuit.}
To isolate induction, we repeat a list of distinct words and ask the model to predict
each successive word in the second copy. At step~1{,}000, models pre-pretrained on
Shuffle-Dyck predict the next word correctly 45--47\% of the time, compared with 30\%
for C4 only and 27\% for random tokens. By step~2{,}000, both controls also reach
about 70\% accuracy. We decompile all 15 models at this step.

How does the model know to look at ``green'' when it sees ``blue'' again?
Across 5 conditions and 3 random seeds, we find that
all 15 isolated \drasp{} programs implement the same two steps (\cref{lst:ppt}).
First, a previous-token head at ``green'' reads the layer-0 MLP's representation of
``blue''. Several induction heads then use this representation as a key at ``green''
\citep{elhage2021mathematical}. At the second ``blue'', their queries match this key,
so they attend to ``green'' and copy its representation. The layer-0 MLP supplies both
the query at ``blue'' and the value copied from ``green''.

The same computation can occur at different depths. For example, when we transfer only the MLPs,
the induction heads appear four layers earlier on average than in C4-only models
(layer~4.2 vs.\ 8.2).

\paragraph{Concurrent work.}
\citet{fittschen2026survives} show that transferring an induction circuit accounts for
most of the early gain from natural-language pre-pretraining. On repeated random
tokens, they see no earlier induction after Shuffle-Dyck. On C4 text, we see earlier induction
across three Shuffle-Dyck transfer conditions. By varying which weights we transfer and
decompiling the resulting models into \drasp{}, we find that models can learn the same
circuit sooner even when they inherit none of its attention heads.

\suppressfloats[t]
\section{Data mixing}
\label{sec:mixing}

In \cref{sec:ppt}, we changed the weights the model starts with. Here we keep the starting weights
fixed within each pair of runs and change how often the model sees a data domain during training.
To test whether earlier circuit formation accompanies faster learning, we track when models learn
to look up a variable on LEGO (\cref{sec:lego}) and to find the subject of a verb during natural-language
pretraining (\cref{sec:olmix}).

\subsection{Skill-it on LEGO}
\label{sec:lego}

\begin{figure}[t]
\centering
\begin{subfigure}{\linewidth}
  \centering
  \includegraphics[width=0.36\linewidth]{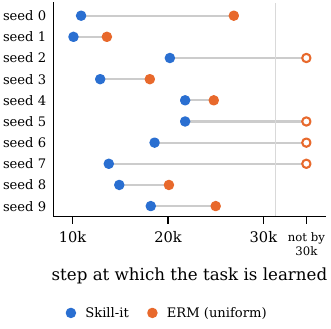}\hfill
  \includegraphics[width=0.62\linewidth]{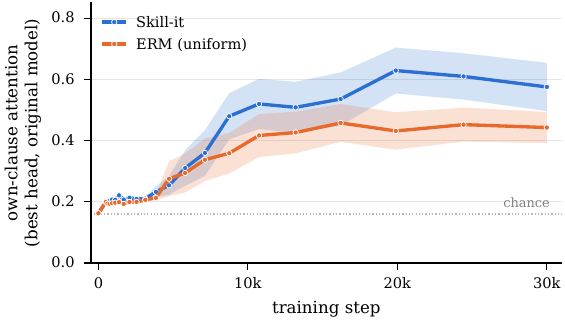}
  \caption{The left plot shows when accuracy reaches 90\% at every depth. Hollow markers
  indicate runs that fall short by step~30k. The right plot shows mean attention to the
  queried clause ($\pm 1$~SEM). ERM has nine seeds at step~30k because seed~3 stopped early.}
  \label{fig:lego-training}
\end{subfigure}

\medskip
\begin{subfigure}{\linewidth}
\begin{lstlisting}
# Python predicate: attend_queried_argument
# Skill-it                                      # ERM
s = select(q=bias, k=bias, 'rot')               s = select(q=bias, k=bias, 'rot')
L1H0_out = aggregate(s, v=mlp0)                 L1H0_out = aggregate(s, v=mlp0)

s = select(q=bias, k=bias, 'rot')               s = select(q=bias, k=bias, 'rot') + ...
L2H2_out = aggregate(s, v=mlp0)                 L2H2_out = aggregate(s, v=mlp0)

s_L3H1 = ( select(q=L2H2_out, k=L1H0_out,       s_L3H1 = ( select(q=L2H2_out, k=L1H0_out,
                  'pass') + ... )                                 'pass') + ... )
\end{lstlisting}
  \caption{In both programs (seed~1, step~30k), \texttt{L1H0} copies each clause's
  variable to its argument and \texttt{L2H2} copies the queried variable to the answer
  position. \texttt{L3H1} matches the two names. For a query about \texttt{a}, both
  \texttt{L3H1} and the predicate select the argument \texttt{b} in
  \mbox{\texttt{a = not b}}. We show one path through each circuit.}
  \label{fig:lego-code}
\end{subfigure}
\caption{\textbf{Skill-it and ERM learn the same lookup, but Skill-it solves LEGO sooner.}}
\label{fig:lego}
\end{figure}

\paragraph{Setup.} LEGO \citep{zhang2022unveiling} presents a chain of five variable assignments
(\texttt{c = val 1 , a = not b , b = val c , \dots}) and asks for the value of one variable.
Each clause either copies its argument (\texttt{val}) or negates it (\texttt{not}). For example,
\texttt{b} copies the value of \texttt{c}, and \texttt{a} negates the value of \texttt{b}.
The \emph{depth} of a query is the number of steps from the root variable to the queried variable.
In this example, \texttt{c} has depth~0, \texttt{b} depth~1, and \texttt{a} depth~2.
We randomize variable names and clause order, and treat each query depth from 0 to 4 as a separate skill.

We train 6-layer GPT-NeoX models with 4 heads per layer and $d=128$ for 30{,}000 steps using language-modeling
loss on all tokens except \texttt{<bos>}. We compare uniform mixing (ERM) with Skill-it \citep{chen2023skillit}, which updates the
depth distribution using held-out losses and a dependency graph between depths. Paired runs across 10 seeds share initialization, evaluation sets,
and the initial random seed for sampling data. We consider LEGO solved when accuracy first reaches
90\% at every depth.

Consider a query about \texttt{a} in the example above. The model needs to find the clause
\texttt{a = not b} and work out the value of \texttt{b}. We track when models attend to the queried clause
and when they solve LEGO (\cref{fig:lego-training}) and decompile the lookup under both mixtures
(\cref{fig:lego-code}). For seeds 0--2, we decompile checkpoints before and after the
observed transitions. For circuit extraction, we target
$0.90$ agreement on the top answer token and minimize KL over the full vocabulary.

\paragraph{Models find the queried clause by matching variable names.}
In all five successful runs we decompile (ERM seed 2 does not solve the task), the model looks up the variable in two stages.
Early heads tag each clause with its left-hand variable and the answer position with the queried variable.
A layer-3 head then attends to the clause whose tag matches the query, using only the content of the tags
(\sel{X\_out}{Y\_out}{pass}). For example, for seed~1 trained using Skill-it and ERM,
the Python predicate \texttt{attend\_queried\_argument} describes where \texttt{L3H1} attends from
the answer position (\cref{fig:lego-code}). It selects the argument of the queried clause.
\Cref{app:program} shows the one-hop Python program for this Skill-it run.


\paragraph{Skill-it solves LEGO in all ten runs.}
In nine of these runs, we observe attention to the queried clause before the model solves the task
(\cref{fig:lego-training,app:lego}). ERM solves LEGO in six runs, each time later than
Skill-it with the same seed. In two of the four failed runs, ERM learns to find
the queried clause but never solves LEGO.



\subsection{OLMix in natural-language pretraining}
\label{sec:olmix}

\begin{figure}[!t]
\centering
\begin{subfigure}{\linewidth}
  \centering
  \includegraphics[width=\linewidth]{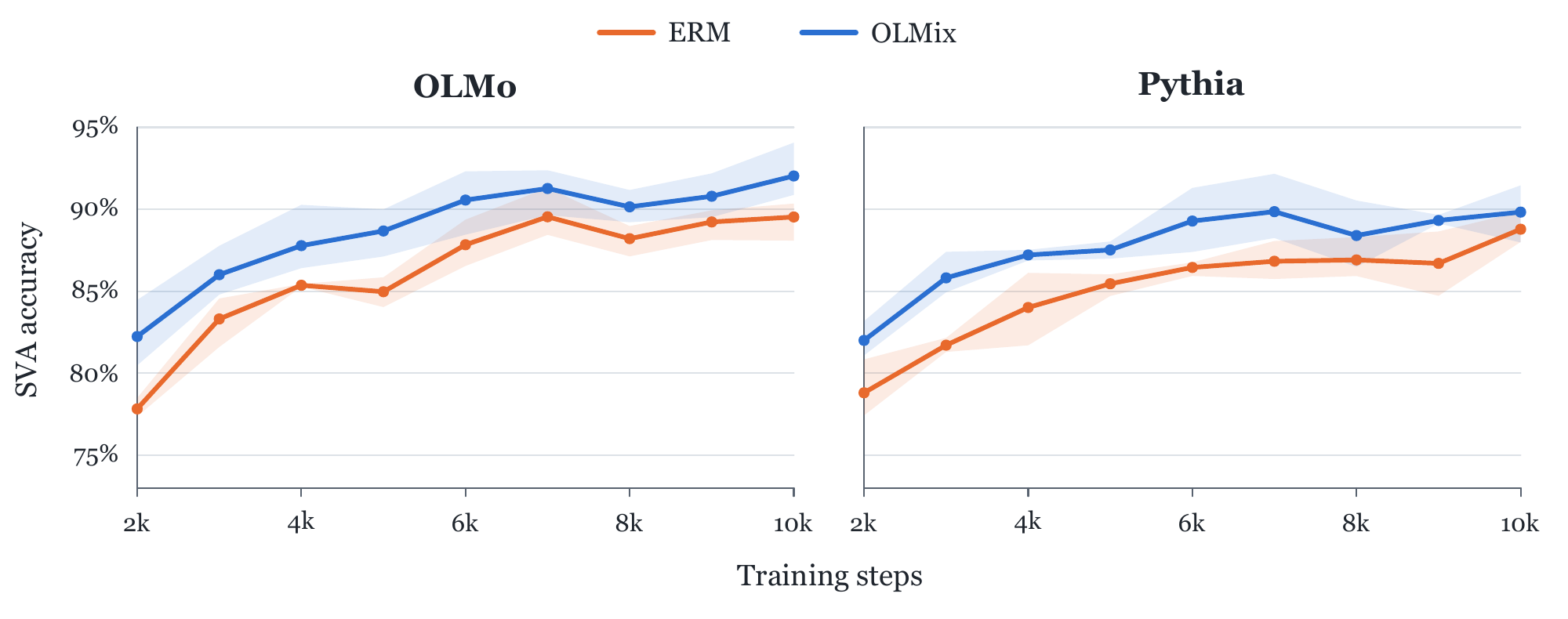}
  \caption{We average next-token accuracy on four SVA templates and full-sentence
  accuracy on three BLiMP agreement paradigms \citep{warstadt2020blimp}.
  Lines show the mean across three seeds and shading spans their range.}
  \label{fig:olmix-accuracy}
\end{subfigure}

\medskip
\begin{subfigure}{\linewidth}
\begin{lstlisting}
# Python predicate: attend_clause_subject
# OLMix                                            # ERM
s = ( select(q=bias, k=mlp0, 'rot')                s = ( select(q=bias, k=mlp0, 'rot')
    + select(q=bias, k=mlp0, 'pass')                   + select(q=bias, k=mlp0, 'pass')
    + select(q=bias, k=bias, 'rot') )                  + select(q=bias, k=bias, 'rot') )
L6H6_out = aggregate(s, v=mlp5)                    L6H6_out = aggregate(s, v=mlp3)

s_L8H6 = select(q=bias, k=L6H6_out, 'rot') + ...   s_L9H2 = select(q=bias, k=L6H6_out, 'rot') + ...
\end{lstlisting}
  \caption{In the Pythia models (seed~42, step~2k), \texttt{L6H6} scores positions
  using the same three terms. Under OLMix, subject head \texttt{L8H6} uses the values
  \texttt{L6H6} reads from the layer-5 MLP as keys. Under ERM, \texttt{L9H2} uses those
  from the layer-3 MLP. We show one term per subject head.}
  \label{fig:olmix-code}
\end{subfigure}
\caption{\textbf{OLMix speeds up agreement learning in both architectures.}}
\label{fig:olmix}
\end{figure}

We test whether OLMix helps models learn subject--verb agreement sooner
(\cref{fig:olmix-accuracy}) and decompile their agreement circuits to see how they
identify the subject under each mixture (\cref{fig:olmix-code}).

\paragraph{Training mixtures.} We compare uniform mixing (ERM) with
OLMix \citep{chen2026olmix}, which fits static domain weights on 20M-parameter proxies. We train models with the OLMo-150M
\citep{groeneveld2024olmo} and Pythia-160m (GPT-NeoX) architectures for 50{,}000 steps on five DataDecide domains
\citep{magnusson2025datadecide}. For each of three seeds, we train one model under ERM and one
under OLMix from the same initial weights, giving six runs per architecture
(\cref{app:repro}). OLMix allocates about 23\% to arXiv, 32\% to C4, less than 1\% to
Open-Web-Math, 19\% to Reddit, and 26\% to StackExchange, versus 20\% each under ERM. OLMix cuts final mean perplexity by 4.6\% in OLMo and 4.4\% in Pythia
models (\cref{fig:olmix-ppl}).

We decompile the agreement circuit in all 12 runs at steps~2k and~50k. The resulting 24 recovered programs reproduce
95--99\% of the original models' choices (\cref{tab:olmix-programs,tab:olmix-s4344}). At step~50k, model attention to the subject ranges from 0.67 to 0.84
in the pruned circuit and from 0.47 to 0.92 in the original model.
In each of the six Pythia runs, the head that attends most strongly to the subject
at step~2k still does so at step~50k.
In OLMo, the top subject head changes in all 3 OLMix runs and 1 of 3 ERM runs (\cref{fig:olmix-code}).


\paragraph{Agreement accuracy during training.}
In both architectures, mean SVA accuracy is higher under OLMix than under ERM at every
checkpoint from step~2k through step~10k (\cref{fig:olmix-accuracy}).
At step~2k, OLMix leads by 4.4 percentage points in OLMo and 3.2 points in Pythia.
By step~50k, both gaps have narrowed to less than one percentage point.
Under OLMix, both architectures also learn to rely on subject attention earlier
(\cref{fig:olmix-form}).

\begin{figure}[t]
\centering
\includegraphics[width=0.55\linewidth]{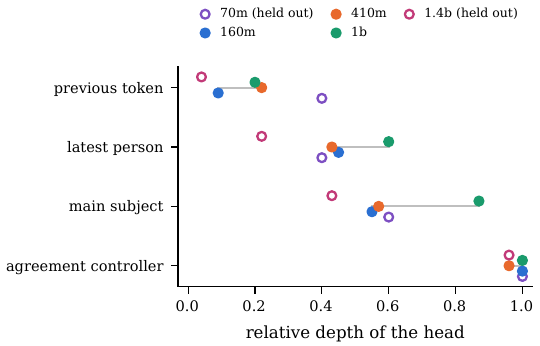}\hfill
\includegraphics[width=0.4353\linewidth]{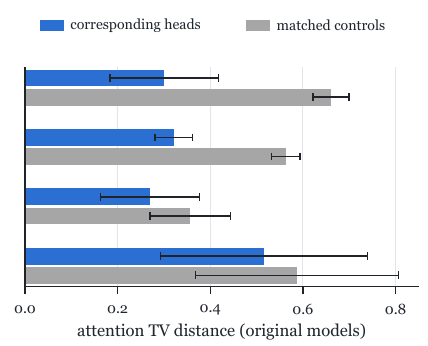}
\caption{\textbf{Agreement heads recur in the same order across model sizes.}
Left, hollow markers denote held-out models. Right, lower total variation (TV) distance
means more similar attention. Bars show the midpoint and whiskers the range across
all pairs of 160m, 410m, and 1b.}
\label{fig:pythia}
\end{figure}

\section{Model scale}
\label{sec:pythia}

\paragraph{Setup.}
We compare five Pythia models trained on the same data in the same order \citep{biderman2023pythia}.
We hold out the smallest and largest models, Pythia-70m and 1.4b. To develop predicates describing
where heads attend, we decompile Pythia-160m, 410m, and 1b at their final checkpoints on pooled
agreement templates and eight BLiMP tasks. We freeze the predicates and test them in both held-out
models before decompiling either one (\cref{app:hparams-eval}).

\paragraph{The same four heads recur in the same relative order.}
We match heads by how they distribute attention over grammatical roles on the same prompts
and how well the same predicates reproduce their effects (\cref{sec:programs}).
Although the models range from 6 to 24 layers, we find the same sequence of predicates
in all five, including both held-out models (\cref{fig:pythia}, left).
The first two heads attend to the previous token (\texttt{prev\_token}) and the most
recently mentioned person (\texttt{attend\_latest\_person}).
A later head attends to the sentence's main subject (\texttt{attend\_main\_subject}).
Near the output, the agreement controller attends to the subject of the upcoming verb.
In ``The keys that the guard carries are heavy,''
the main subject is ``keys.'' The controller targets ``guard'' for ``carries'' and
``keys'' for ``are.''

In all five models, we find a head for which the previous-token predicate passes
the substitution test on all 12 tasks. In four models, we also find a head for which
the agreement controller predicate passes on all seven agreement tasks. In Pythia-70m,
it passes on five of seven (\cref{app:scale-tests}).

Across models, heads assigned the same predicate tend to attend to the same tokens
(\cref{fig:pythia}, right). On identical prompts, the smaller model's head matches
its counterpart in the larger model more closely, on average, than it matches other
heads at similar depths. This holds for all four roles in all three model pairs.
For main-subject heads and agreement controllers, the match is strongest between
410m and 1b (\cref{app:scale-heads}). A predicate specifies where to attend, while
TV distance compares the full distribution of attention. Even if two heads give
the most weight to the previous token, their TV distance is nonzero if one gives
it more weight than the other.

\paragraph{The same predicate can have different \drasp{} implementations.}
Consider how the agreement circuits in Pythia-1b and Pythia-160m implement
\texttt{prev\_token}. In 1b, \texttt{L3H5} scores each position with a single
\texttt{select} term that depends only on distance. In 160m, \texttt{L1H2} adds
two more terms that read from the layer-0 MLP. In both programs, the positional
term peaks one token back, favoring exactly the position that \texttt{prev\_token}
selects (\cref{app:scale-heads}).

\section{Related work}
\label{sec:related}

\paragraph{Decompiling transformers into programs.}
RASP \citep{weiss2021thinking} characterizes what transformers express and learn
\citep{zhou2024algorithms,yang2024counting,huang2025formal}, with prior work compiling programs into weights
\citep{lindner2023tracr} or constraining training for readability \citep{friedman2023learning}. Reverse-engineering
unconstrained networks into code has focused on small algorithmic models---recurrent nets \citep{michaud2024opening}
and small transformers pruned to \drasp{} \citep{huang2026decompiling}. We adopt the \drasp{} structure and three-pass
optimal-ablation pruning \citep{li2024optimal} of \citet{huang2026decompiling}, scale them to pretrained Pythia and
OLMo models up to 1.4B parameters, and replace small-vocabulary primitive matching with executable Python predicates.

\paragraph{Circuits, explanations, and conservation across models.}
Circuit analysis localizes causal pathways \citep{elhage2021mathematical,wang2023interpretability}, and recent work
automates this process with pruning and patching \citep{conmy2023towards,bhaskar2024finding,li2024optimal}
or features from sparse autoencoders (SAEs) and transcoders \citep{cunningham2024sparse,marks2025sparse,dunefsky2024transcoders}.
Our agreement templates follow \citet{marks2025sparse}. Some work scores natural-language explanations
by simulation \citep{bills2023language,schwettmann2023find,shaham2024multimodal}.
\citet{hayes2026explaining} synthesize Python predicates for individual heads. We test these predicates in pruned \drasp{} graphs and combine those that pass into an end-to-end
high-level causal model \citep{geiger2021causal}. We measure how often the program agrees with the original
model and how the model's choices change when we replace a head's attention pattern with one computed from a predicate.
We freeze the predicates before held-out evaluation to limit the risk of relying on circuits the LLM
recalls from prior work \citep{haklay2026pitfalls}. In closely related work, \citet{tigges2024llm} show that algorithms persist across Pythia checkpoints and scales even
as head indices change. Studies of whether neurons and SAE features recur across models report mixed
results that can depend on the seed \citep{olah2020zoom,chughtai2023toy,gurnee2024universal,paulo2025sparse}.
Frozen predicates let us test the same
hypothesis about a head's role across models by substituting its attention pattern (\cref{sec:pythia}).

\paragraph{Training dynamics and developmental transitions.}
Targeted studies track known mechanisms across phase changes, including induction heads \citep{olsson2022context},
grokking \citep{nanda2023progress}, abrupt syntax acquisition in masked language models \citep{chen2024sudden}, and in-context learning
\citep{reddy2024mechanistic,singh2024needs,edelman2024evolution}. Complementary model-agnostic methods detect
when transitions occur via latent-state models \citep{hu2023latent}, the local learning coefficient
\citep{hoogland2024loss,wang2025differentiation}, loss decompositions \citep{kangaslahti2026hidden}, or tracked sparse
features \citep{xu2024tracking,bayazit2026crosscoding,ge2026evolution}. Decompilation costs more per checkpoint but also identifies
which algorithm the model uses before and after a transition.

\paragraph{Data interventions.}
Pre-pretraining on formal or synthetic languages transfers structural biases
\citep{papadimitriou2020learning,chiang2022transferability,ri2022pretraining,wu2022insights,hu2025circuits}, while
curricula \citep{bengio2009curriculum}, domain mixtures \citep{xie2023doremi,jiang2024adaptive,chen2026olmix}, and
skill-graph schedules \citep{chen2023skillit} improve loss and accuracy. Prior mechanistic work shows how the data distribution shapes the emergence of in-context
learning \citep{chan2022data,reddy2024mechanistic}, syntactic biases \citep{mueller2023plant}, and which
heads persist after pre-pretraining \citep{hu2025circuits}. We ask whether interventions that reduce loss
change which circuits form or how soon they form. In our experiments, the same circuits form earlier.

\section{Discussion}
\label{sec:discussion}

Comparing only the final checkpoints would miss much of the effect of data mixing. By the end of
training, models trained with OLMix and uniform mixing rely on subject attention to a similar degree.
Yet by step~4k, Pythia models trained with OLMix already rely on it as much as those trained
with uniform mixing do at step~10k (\cref{sec:olmix}). On LEGO, Skill-it often helps models find the clause
that defines the queried variable earlier in training, before they can reliably compute its value
(\cref{sec:lego}). In both settings, changing the mixture affects how soon models learn
an intermediate step that they eventually perform in much the same way.

How can transferring MLPs help a model learn an attention circuit? In every induction
program, the first MLP supplies both the representation of the current token and the
representation of the previous token against which it is matched (\cref{sec:ppt}).
One possibility is that pre-pretraining makes these representations easier to match.
Transferring all MLPs together leaves open which MLPs contribute to the speedup and
how much of the improvement in C4 loss comes from earlier induction.

What persists across models also depends on how we compare them \citep{tigges2024llm}. In each
pair of OLMo runs, different heads take the lead in attending to the subject even though the runs
start from identical weights (\cref{sec:olmix}). Across a $20\times$ range of Pythia sizes,
we can identify the same four agreement roles in the same relative order (\cref{sec:pythia}).
For the previous-token and latest-person heads, simple rewrites of the \drasp{} programs show how
different heads carry out the same computation (\cref{app:scale-heads}). Matching heads by what
they compute lets us follow a role even when it moves to a different layer.

\paragraph{Limitations.}
Our Python programs describe idealized versions of the circuits we find. For the heads we
verify, the programs capture most of the variation in attention patterns across prompts. The
circuits in the model sometimes carry out these computations imperfectly, and the programs can
miss the resulting errors. For example, our Pythia-160m agreement program always identifies the
grammatical subject and chooses the verb that agrees with it. It reproduces the model's choices
on 94.9\% of held-out prompts but predicts none of the model's agreement errors (\cref{app:validation}).
We can also identify a head's role without fully explaining how it works. The latest-person and
main-subject predicates sometimes fail the substitution test
(\cref{app:scale-tests}). On LEGO, the program built from verified heads abstains at depths~2 and~3
because we have yet to explain how one head and two MLPs perform the additional steps
(\cref{app:program}).

\paragraph{Future work.}
One way to distinguish competing explanations is to predict when a model will make an error.
For example, in ``The keys to the cabinet \ldots'', a model might choose ``is'' because
it attends to ``cabinet'' or because it attends to ``keys'' but fails to recover its number.
Using a sentence with the same structure and subject number that the model gets right, we could
transfer just the subject head's attention pattern or just the values it reads \citep{geiger2021causal}.
Tracking which intervention corrects the error
across checkpoints could tell us whether a new training mixture helps models find the subject sooner
or use its number more reliably.

\section*{Acknowledgments}
This work was supported in part through the NYU IT High Performance Computing resources, services, and staff expertise.
MYH is supported by the NSF Graduate Research Fellowship.

\section*{AI Statement}
AI assistants (Gemini~4~Neon, Claude~Opus~5.5, and GPT-6.3~Astra) were used throughout this project to assist with code development,
experiments and analysis, and manuscript drafting and editing. All claims and results were verified by the author.

\bibliography{references}

\appendix

\section{Experimental details and reproducibility}
\label{app:details}

\Cref{app:hparams-eval,app:hparams-pipeline,app:validation} describe the evaluation benchmarks,
the decompilation pipeline, and the validation of end-to-end programs, respectively.
\Cref{app:hparams-train} gives the training setups and additional results for the data interventions.
\Cref{app:scale} gives additional results and setup details for Pythia, and \cref{app:program}
walks through a complete LEGO program. All file paths are relative to the
\pdeclink{}{\texttt{pdec} repository}.

\subsection{Evaluation benchmarks and prompt counts}
\label{app:hparams-eval}

For subject--verb agreement, we use the four templates of \citet{marks2025sparse} listed below.
For \texttt{sva\_all}, we shuffle each template's training and test files separately with Python's
\texttt{random.Random(len(sub))}, where \texttt{sub} is the template name below. We take the first
600 training and 150 test rows, or all available rows if fewer, and concatenate in the order listed.
Single-template tests use the full test file. Each row gives two prompts, clean then patch, with
the correct and incorrect answers exchanged.
To compare model sizes (\cref{sec:pythia}), we test predicates on 12 minimal-pair tasks with $256$
held-out prompts each. We prepend 0--3 context sentences to each prompt by setting \texttt{n\_context} to $[0,3]$.
\begin{itemize}
  \item \textbf{Four SVA templates:} \texttt{simple}, \texttt{nounpp}, \texttt{rc}, \texttt{within\_rc}.
  \item \textbf{Three BLiMP agreement paradigms:}
  \texttt{regular\_\allowbreak plural\_\allowbreak subject\_\allowbreak verb\_\allowbreak agreement\_1},
  \texttt{irregular\_\allowbreak plural\_\allowbreak subject\_\allowbreak verb\_\allowbreak agreement\_1}, and
  \texttt{distractor\_\allowbreak agreement\_\allowbreak relational\_\allowbreak noun}.
  \item \textbf{Two BLiMP anaphor paradigms:}
  \texttt{anaphor\_\allowbreak gender\_\allowbreak agreement} and
  \texttt{anaphor\_\allowbreak number\_\allowbreak agreement}.
  \item \textbf{Three BLiMP determiner--noun paradigms:}
  \texttt{determiner\_\allowbreak noun\_\allowbreak agreement\_1},
  \texttt{determiner\_\allowbreak noun\_\allowbreak agreement\_\allowbreak irregular\_1}, and
  \texttt{determiner\_\allowbreak noun\_\allowbreak agreement\_\allowbreak with\_\allowbreak adjective\_1}.
\end{itemize}

In each BLiMP paradigm, we hold out every tenth pair (zero-based indices $0,10,20,\ldots$).
For pruning and predicate tests, we use BLiMP's shared prefix and compare only the first tokens of
the two continuations on all tasks. We skip empty prefixes and pairs with identical first tokens.
For each task, we shuffle example indices with a fresh Python random generator, take indices from
the end, and reshuffle when exhausted. After each draw we sample the context length uniformly,
then sample grammatical sentences with replacement from the same split, joining them and the
prefix with spaces before tokenization. We prepend the tokenizer's end-of-text token as a start
token except in pre-pretraining. We use seed~99 for original-model attention scans and restart
from seed~4242 for each predicate test, knockout, and program evaluation.

The Pythia development pruning suite additionally includes four one-prefix BLiMP paradigms
(\texttt{irregular\_\allowbreak past\_\allowbreak participle\_\allowbreak verbs},
\texttt{principle\_A\_case\_1}, \texttt{principle\_A\_case\_2}, \texttt{principle\_A\_domain\_1}) for cross-task
specificity comparisons. In \cref{sec:olmix}, behavioral curves (\cref{fig:olmix-behaviour}) evaluate domain perplexity
on 64 held-out windows of $1{,}024$ tokens per domain and full-sentence BLiMP on 200 pairs per paradigm.

\subsection{Decompilation pipeline and predicate selection}
\label{app:hparams-pipeline}

\paragraph{Three-pass \drasp{} pruning (Stage~1, \cref{sec:extract}).}
At each checkpoint, we extract a sparse \drasp{} circuit in three passes. We run all three in
\texttt{float32} and learn a constant to replace each masked contribution.
\begin{enumerate}
  \item \textbf{Pass~1 (residual edges):} prunes component-to-component residual connections, selecting which earlier
  heads and MLPs each downstream head and MLP reads.
  \item \textbf{Pass~2 (value paths):} splits each surviving attention head by its value source and prunes value-path
  edges.
  \item \textbf{Pass~3 (bilinear query--key terms):} expands each surviving head's attention score into individual
  bilinear query--key terms---offset-dependent rotary terms (\texttt{rot}) and content-only unrotated terms
  (\texttt{pass})---and prunes individual terms.
\end{enumerate}
\Cref{tab:hparams-shared} lists the shared optimization and convergence settings and the criteria for fitting
and selecting predicates. \Cref{tab:hparams-prune} shows how we vary normalization in Pass~1,
position groups, step budgets, batch sizes, sparsity coefficients, and selection thresholds across experiments.

\paragraph{Mask optimization and selection.}
We use seed~0 for training prompts and 12345 for held-out prompts, resetting the Python, NumPy,
and PyTorch generators to the pass number (1--3) at the start of each pass. For an edge with
logit $z$, let $p=\sigma(z)$ and $w=\max(10^{-6},p(1-p))$. For each example and edge, draw
$u\sim U[0,1]$ and clip $(p-u)/w+1/2$ to $[0,1]$. Remove edges disconnected from the output.
For the backward pass, treat $w$ as constant and multiply the gradient through $p$ in this
mask by $wB/n$, where $B$ is the repeated batch size and $n$ counts masks for this edge in
$(0.001,0.999)$. Use zero if $n=0$. The penalty is the sum of edge probabilities times the
sparsity coefficient, ramped up separately in each pass. We use the same target coefficient
in all three passes of a run.

At each pass we consume 10 held-out batches for the all-edges baseline followed by 20 for the
learned circuit, keeping connected edges with $z>0$. We stop before Pass~2 if its graph exceeds
the edge cap. Among runs reaching the furthest pass, we select the circuit with the fewest edges
that meets the accuracy threshold, breaking ties by run path. If none qualifies, we select the most accurate circuit. For minimal
pairs, set the collection threshold explicitly to $0.95$.

\paragraph{Predicate definitions and fitting.}
In \pdeclink{/blob/main/pdec/concepts.py}{\texttt{pdec/concepts.py}}, we join subword tokens for lexical lookup and mark the last
subtoken of the selected word. The main subject is the first noun or name in the current
sentence (delimited by periods, exclamation marks, or question marks). The agreement
controller predicate selects the main subject by default. It switches to the first nominal after the most recent
``that'', ``who'', ``which'', or ``whom'' if that nominal ends at the query.
The latest-person rule selects the most recent name or noun with a WordNet person sense in
the sentence. The previous-token rule selects $i-1$ at query $i$.

For each head, initialize the predicate and position-0 weights to $(1,1)$. Sweep twice through
these coordinates in order, each time taking the first minimum on the ascending grid in
\cref{tab:hparams-shared}. Minimize mean $D_{\mathrm{KL}}(P\Vert Q)$ from observed to predicted
attention on the scored rows. We use the same eight batches of 32 prompts for fitting and
substitution. These prompts are held out from pruning. In \cref{app:scale-tests}, we also
fit the weights using a different sampling seed or the training split.
We substitute the fitted pattern at every causal query. A knockout
redirects all attention to position~0, the first text token when the start token is absent.

\paragraph{Adapting pruning to GPT-NeoX/Pythia and OLMo/Llama.}
We make five changes to apply \drasp{} pruning to these pretrained models.
\begin{itemize}
  \item \textbf{Residual topology and block components.} Pythia/GPT-NeoX uses a parallel residual, so the MLP at
  layer~$\ell$ reads only layers~$<\ell$ and not layer~$\ell$'s attention. In OLMo/Llama, the residual connections are sequential, so
  MLP~$\ell$ also reads the attention output of layer~$\ell$. These models use RMSNorm, SwiGLU, and
  full-dimension RoPE without linear biases.
  \item \textbf{LayerNorm variance by position.} Position~0 acts as an attention sink whose
  residual-stream norm is much larger than that of later positions. Rather than pooling a single variance across all
  tokens, we maintain separate linearized normalization variances across $G$ position groups (\cref{tab:hparams-prune}).
  \item \textbf{Rotary key-bias terms.} Under GPT-NeoX's partial rotary embeddings, key biases interact non-trivially
  with relative position offsets and therefore receive their own bilinear selector terms.
  \item \textbf{Exact constant folding between passes.} After each pass, we fold the learned constants for
  masked edges into downstream biases. The next pass starts from a model that computes exactly the same
  function as the pruned model from the previous pass.
  \item \textbf{Selective LayerNorm/RMSNorm linearization.} For Pythia-410m, Pythia-1b, Pythia-1.4b, and OLMo-150M,
  Pass~1 retains exact LayerNorm/RMSNorm because linearizing normalization across the full unpruned graph causes KL
  divergence to spike. With SwiGLU, errors in the scale of the position-0 token compound quadratically.
  In Passes~2 and~3, we linearize attention and unembedding norms using variances from the pruned
  Pass-1 graph. For OLMo/Llama we keep the input norm of each SwiGLU MLP exact in all three passes.
  This preserves path linearity because we treat the entire MLP as a single vertex.
\end{itemize}

\begin{table}[htbp]
\centering
\caption{Hyperparameters shared across all Stage~1 three-pass \drasp{} pruning runs and Stage~2 predicate selection and
end-to-end program scoring (\cref{sec:extract,sec:programs}). All passes run in \texttt{float32}, using Monte Carlo mask
sampling (\texttt{n\_repeat} $=4$) with learned optimal-ablation constants, followed by two-pass coordinate descent for
predicate weight fitting. We keep predicates with positive weight and substitution cost $\leq 0.02$.}
\label{tab:hparams-shared}
\footnotesize
\setlength{\tabcolsep}{3pt}
\begin{tabular}{ll}
\toprule
setting & value \\
\midrule
precision (pruning \& evaluation) & \texttt{float32} \\
edge-mask init (\texttt{init\_sample\_param}) & $10.0$ \\
mask sampler optimizer & AdamW, $\text{lr}=0.1$, $\beta=(0.9, 0.995)$, wd $0$, grad clip $5.0$ \\
constant / ablation optimizer & AdamW, $\beta=(0.9, 0.999)$, wd $0$ \\
constant LRs (\texttt{oa}/\texttt{vb}/\texttt{qb}/\texttt{kb}, \texttt{out\_oa}, \texttt{log\_var}) & $2\times10^{-3}$, $10^{-4}$, $10^{-2}$ \\
mask MC repeats (\texttt{n\_repeat}) & $4$ ($B/4$ unique prompts $\times 4$ independent masks) \\
sparsity-coefficient warmup & linear ramp from $0$ over \texttt{coef\_warmup\_steps} per pass \\
convergence criterion & all mask logits outside $(-1, 1)$ for \texttt{min\_steps\_after\_converged} \\
held-out evaluation per pass & $20$ batches \\
selector weight grid (\texttt{[concept, to\_bos]}) & $\{0, 0.25, 0.5, 1, 2, 4, 8, 16, 32\}$ (2-pass coord.\ descent on KL) \\
single-predicate temperature grid $\beta$ & $\{0.03, 0.1, 0.3, 1, 2, 4, 8, 16, 32, 64, 128\}$ \\
predicate selection & $256$ held-out/item ($8\times32$, seed $4242$) \\
& $w_{\text{concept}}>0$, substitution cost $\leq 0.02$ \\
end-to-end scoring (\cref{tab:programs}) & $1{,}024$ held-out prompts (seed $4242$) \\
\bottomrule
\end{tabular}
\end{table}

\begin{table}[htbp]
\centering
\caption{Pruning hyperparameters by experiment (\cref{sec:extract}). The column for 160m / PPT$^*$ covers
Pythia-160m, pre-pretraining (PPT) on agreement, and Pythia OLMix models. We use batch size $64$ and
\texttt{max\_stage2\_edges} $=3{,}500$ in place of the defaults of $128$ and $8{,}000$.
For Pythia OLMix models we sweep $\{3\times10^{-4}, 10^{-3}\}$. Shuffle-Dyck uses $G=2$.
On minimal pairs we optimize KL divergence on the logit difference (\texttt{pair\_kl}) and prepend
$0$--$3$ random context sentences. PPT omits \texttt{<bos>}. LEGO uses answer-token KL divergence
(\texttt{kl}). At each checkpoint we keep the sparsest program that meets the target. At 6 of the
45 checkpoints in the PPT agreement study, no program reproduces 95\% of the model's choices. At those checkpoints,
we keep the most accurate program, with accuracy ranging from 92.4\% to 94.9\%.}
\label{tab:hparams-prune}
\scriptsize
\setlength{\tabcolsep}{1.5pt}
\begin{tabular}{lccccc}
\toprule
setting & 160m / PPT$^*$ & Pythia-410m & Pythia-1b & OLMo-150M & LEGO (6L) \\
\midrule
objective & \texttt{pair\_kl} & \texttt{pair\_kl} & \texttt{pair\_kl} & \texttt{pair\_kl} & answer \texttt{kl} \\
Pass-1 norm mode & linear & real & real & real & linear \\
position groups $G$ & $8$ & $8$ & $8$ & $8$ & $33$ \\
max steps (Passes 1/2/3) & 4k / 3k / 3k & 6k / 3k / 3k & 6k / 3k / 3k & 6k / 3k / 3k & 3k / 3k / 3k \\
post-conv.\ / warmup & 500 / 500 & 500 / 500 & 500 / 500 & 500 / 500 & 300 / 300 \\
batch size (train / eval) & 64 / 64 & 32 / 32 & 16 / 16 & 32 / 32 & 128 / 256 \\
max Pass-2 edges & 3{,}500 & 3{,}500 & 3{,}500 & 3{,}500 & 20{,}000 \\
sparsity coef sweep & $10^{-4}, 3{\cdot}10^{-4}, 10^{-3}$ & $\{1,3\}{\cdot}10^{-5}, \{1,3\}{\cdot}10^{-4}$ & $10^{-4}, 3{\cdot}10^{-4}$ & $10^{-4}, 3{\cdot}10^{-4}$ & $3{\cdot}10^{-4}, 10^{-3}, 3{\cdot}10^{-3}$ \\
target accuracy & 95\% & 95\% & 95\% & 95\% & 90\% \\
\bottomrule
\end{tabular}
\end{table}

\subsection{End-to-end program validation}
\label{app:validation}

We test how often each program reproduces the choices of the original model and its pruned \drasp{} graph
on $1{,}024$ held-out prompts. As a baseline, we also measure how often a rule that always gives the correct
answer (the oracle) agrees with the model. This comparison matters because a program can agree with a
highly accurate model simply by solving the task correctly. \Cref{tab:programs} reports results for final
Pythia-160m and a pre-pretrained checkpoint on subject--verb agreement, and a Skill-it checkpoint on LEGO.

We evaluate 32 batches of 32 prompts with seed~4242. For agreement we run
\texttt{program\_symbolic.py} for \pdeclink{/blob/main/programs/pythia160m_sva/program_symbolic.py}{Pythia-160m}
(step~143000) and \pdeclink{/blob/main/programs/ppt_sva/program_symbolic.py}{full transfer}
(seed~1, C4 step~1000), both pruned at $10^{-3}$. The corresponding
\texttt{program.py} files for \pdeclink{/blob/main/programs/pythia160m_sva/program.py}{Pythia-160m}
and \pdeclink{/blob/main/programs/ppt_sva/program.py}{full transfer} use fitted readouts and give different results.
For LEGO we run \pdeclink{/blob/main/programs/lego_skillit_step30k/program.py}{\texttt{program.py}} and
\pdeclink{/blob/main/programs/lego_skillit_step30k/program_onehop.py}{\texttt{program\_onehop.py}}
in \pdeclink{/tree/main/programs/lego_skillit_step30k}{\texttt{programs/lego\_skillit\_step30k}} (seed~1, step~30k,
coefficient $3\times10^{-3}$). The table counts abstentions as mismatches. We also report accuracy conditional on answering.

\begin{table}[htbp]
\centering
\caption{End-to-end program validation on $1{,}024$ held-out prompts (\cref{sec:programs}). Each row reports agreement
between the assembled Python program and the original model (vs.\ model) or its pruned \drasp{} graph (vs.\
graph), alongside the pruned graph's agreement with the model (graph vs.\ model) and a grammar/task oracle's
agreement with the model (oracle vs.\ model). On LEGO, ``one-hop'' uses only heads with verified semantics and abstains elsewhere,
answering $61.6\%$ of prompts at $100\%$ accuracy.}
\label{tab:programs}
\footnotesize
\setlength{\tabcolsep}{4pt}
\begin{tabular}{llcccc}
\toprule
target & program & vs.\ model & vs.\ graph & graph vs.\ model & oracle vs.\ model \\
\midrule
Pythia-160m agreement (9 edges) & symbolic & 0.949 & 0.980 & 0.959 & 0.949 \\
Pre-pretrained agreement (15 edges) & symbolic & 0.882 & 0.889 & 0.948 & 0.882 \\
\multirow{2}{*}{LEGO Skill-it, 30k (65 edges)} & full & 1.000 & 0.997 & \multirow{2}{*}{0.997} & \multirow{2}{*}{1.000} \\
 & one-hop & 0.616 & 0.615 & & \\
\bottomrule
\end{tabular}
\end{table}

\begin{itemize}
  \item \textbf{Subject--verb agreement.} In both agreement programs, attention routing is fully symbolic: a
  previous-token head and an early MLP assemble words, and the subject heads select the noun whose number governs the
  verb. Each program chooses the verb form that agrees with that noun. Both programs match the grammar
  oracle on every prompt, so they reproduce the model's choices exactly when the model is correct.
  \item \textbf{LEGO.} The heads with verified semantics alone solve query depths $0$, $1$, and $4$, agreeing with the
  model on all $631$ prompts they answer ($61.6\%$ coverage). Extending the same prompt stream to
  128 batches gives $2{,}439$ answers on $4{,}096$ prompts, all correct against the task oracle.
  The program abstains on depths $2$ and $3$, which rely on one attention head and
  two MLPs whose semantics remain unverified (\cref{app:program}). Although the full program scores $1.000$, the model
  itself is already $100\%$ accurate at this checkpoint, so that score alone cannot distinguish between competing
  mechanisms.
\end{itemize}

\section{Training setups and additional results}
\label{app:hparams-train}

\Cref{tab:hparams-train} summarizes the model architectures and optimization hyperparameters for
the three training interventions (\cref{sec:ppt,sec:lego,sec:olmix}). \Cref{fig:repro} shows the
per-seed changes in held-out loss for pre-pretraining and perplexity for OLMix.

\begin{table}[htbp]
\centering
\caption{Model architectures and training hyperparameters across the three data-intervention studies
(\cref{sec:ppt,sec:lego,sec:olmix}). In OLMix/ERM, both OLMo-150M (no biases; SwiGLU with \texttt{mlp\_ratio} $=8$,
intermediate width $F=3{,}072$ per projection) and the Pythia (GPT-NeoX) model share all optimization settings and
the Dolma~v1.5 tokenizer, isolating architectural differences from mixture effects.}
\label{tab:hparams-train}
\footnotesize
\setlength{\tabcolsep}{3.5pt}
\begin{tabular}{llll}
\toprule
setting & Pre-pretraining (\cref{sec:ppt}) & LEGO (\cref{sec:lego}) & OLMix / ERM (\cref{sec:olmix}) \\
\midrule
architecture & Pythia-160m (GPT-NeoX) & Toy GPT-NeoX & OLMo-150M \& Pythia-160m \\
layers / heads / $d$ / $d_{\text{mlp}}$ & 12 / 12 / 768 / 3{,}072 & 6 / 4 / 128 / 512 & 12 / 12 / 768 / 3{,}072 (both) \\
norm / act.\ / residual & LN / GELU / parallel & LN / GELU / parallel & OLMo: RMSNorm / SwiGLU / seq. \\
 & & & Pythia: LN / GELU / parallel \\
RoPE fraction ($\theta$) & 25\% ($10{,}000$) & 25\% ($10{,}000$) & OLMo: 100\%; Pythia: 25\% ($10{,}000$) \\
tokenizer (vocab) & Pythia BPE (50{,}304) & synthetic LEGO (36) & Dolma v1.5 GPT-NeoX (50{,}304) \\
training precision & \texttt{bfloat16} & \texttt{float32} & \texttt{bfloat16} \\
optimizer & AdamW & AdamW & AdamW \\
$\beta_1, \beta_2$ / $\epsilon$ & $(0.9, 0.999)$ / $10^{-8}$ & $(0.9, 0.98)$ / $10^{-8}$ & $(0.9, 0.999)$ / $10^{-8}$ \\
weight decay / grad clip & $0.0$ / $1.0$ & $0.1$ / $1.0$ & $0.0$ / $1.0$ \\
peak learning rate & $10^{-3}$ & $10^{-3}$ & $5\times10^{-4}$ \\
LR schedule & cosine (min $0.1\times$) & cosine (min $0.1\times$) & WSD ($1\text{k}$ decay, min $0.1\times$) \\
warmup steps & $500$ (per stage) & $500$ & $1{,}000$ \\
global batch $\times$ seq len & $32 \times 2{,}048$ & $128 \times 32$ & $32 \times 1{,}024$ \\
training steps & $500 + 10\text{k}$ (formal + C4) & $30\text{k}$ (all-token LM) & $50\text{k}$ ($1.64\text{B}$ tokens) \\
seeds & $\{0, 1, 2\}$ (3 per arm) & $\{0, \dots, 9\}$ ($0$--$2$ decomp.) & $\{42, 43, 44\}$ (3 per arm/arch) \\
\bottomrule
\end{tabular}
\end{table}

\subsection{Pre-pretraining}
\label{app:ppt}

We use the \pdeclink{/blob/main/scripts/ppt/run_train.py}{\texttt{release} recipe} of \citet{hu2025circuits}. We use TRL's
\texttt{SFTTrainer} with best-fit-decreasing document packing on C4 and omit the \texttt{<bos>} token.
We train for 500 steps on Shuffle-Dyck with $k=64$ bracket types, opening probability $p=0.51$, and
maximum depth $8$, followed by $10{,}000$ steps on C4. The random-token control replaces
Shuffle-Dyck with i.i.d.\ uniform symbols over the same $k=64$ vocabulary. Partial-transfer arms copy either all
transformer blocks and norms with freshly initialized embeddings (blocks), or only MLP weights with embeddings,
attention, and layer norms reset to the C4-only initialization (MLPs only).

The release recipe generates 40{,}000 sequences of length 2{,}048 per formal language in eight
equal chunks, seeding Python and NumPy with the chunk index (0--7). C4 training uses English
shards 00000--00007 in the same order within each seed pair. We restart the learning-rate
schedule at transfer and reset both input and output embeddings in the partial transfers.
We report token-weighted negative log likelihood on the first 512 documents of validation
shard 00000, truncating each to 2{,}048 tokens.

For the training loss curves in \cref{fig:ppt-dynamics}, index the five-step training loss logs from zero. At every tenth entry
$i$, average entries $i-5$ through $i+4$ where available and round to four decimals. Subtract
the same-seed C4-only series, then take a centered five-point moving average. The line and
band give the mean and range across seeds.

\paragraph{Measuring induction on C4.}
For each head, we sum the attention at position $i$ to positions $1\leq j\leq i$ for
which $x_{j-1}=x_i$, then average over positions $i\geq1$ and held-out documents.
We rank the 144 heads separately at each checkpoint and average the top five.
We evaluate at C4 steps $0$, $250$, $500$, $1$k, $2$k, $4$k, $6$k, $8$k, and $10$k,
with additional measurements at $300$, $400$, $600$, and $800$ for full transfer and
both controls.

At step~500, mean induction attention is $0.154$ for MLPs only, $0.120$ for full
transfer, $0.110$ for blocks, $0.052$ for C4 only, and $0.058$ for random tokens.
All nine Shuffle-Dyck runs also exceed their same-seed C4-only controls if we use
the highest-scoring head or count heads with scores above $0.05$.
In full transfer, none of the five highest-scoring heads at either step~500 or
step~1{,}000 are among the twelve most important heads for Shuffle-Dyck in the
same run. With blocks transfer, the overlap across seeds is 3 of 15 heads at
step~500 and 1 of 15 at step~1{,}000.

\begin{figure}[htbp]
\centering
\begin{subfigure}[t]{0.49\linewidth}\centering
  \includegraphics[width=\linewidth]{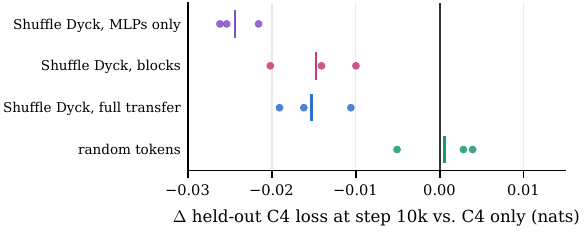}
  \caption{Pre-pretraining.}\label{fig:ppt-loss}
\end{subfigure}\hfill
\begin{subfigure}[t]{0.49\linewidth}\centering
  \includegraphics[width=\linewidth]{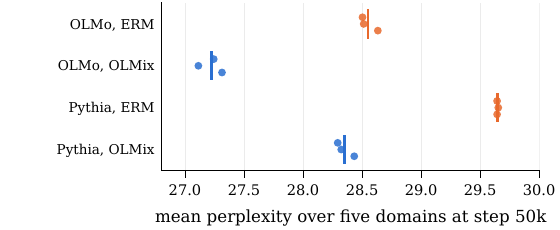}
  \caption{OLMix.}\label{fig:olmix-ppl}
\end{subfigure}
\caption{\textbf{Shuffle-Dyck lowers held-out loss and OLMix lowers perplexity across seeds.}
Panel~(a) shows the change in C4 loss relative to C4-only at step~10k.
Panel~(b) shows mean perplexity across five domains at step~50k.
Dots represent runs and bars show seed means.}
\label{fig:repro}
\end{figure}

\paragraph{Induction and loss.}
At step~500, we subtract the C4-only score and loss for the same seed from each of
the other four conditions. Across the resulting twelve pairs, the change in induction
attention correlates with the change in held-out loss at $r=-0.72$ and with the change
in training loss at $r=-0.89$. The association is weaker across all five checkpoints
with held-out loss measurements from step~250 to step~10k. The correlation with
held-out loss is $r=-0.32$ across 60 paired differences and $r=-0.43$ across all
75 observations after subtracting the mean at each step. These correlations are
descriptive since the same runs and controls enter multiple comparisons.
At step~10k, held-out loss relative to C4 only is $-0.024$ nats for MLPs only,
$-0.015$ for both full and blocks transfer, and $+0.001$ for random tokens
(\cref{fig:ppt-loss}).

\paragraph{Decompiling induction.}
We present the same sequence of 8--12 distinct words twice without a start token and score
next-token predictions from the fourth word of the second copy onward. At step~2{,}000,
we prune with linearized LayerNorm, $G=8$, and a sparsity coefficient of $5\times10^{-3}$.
The programs retain 9--14 selector edges and reproduce 74.2--85.1\% of the original
models' top predictions. They predict the correct word 72.4--88.0\% of the time,
more often than the original model in each run.

Each program has one to three previous-token heads and five to ten induction heads.
The previous-token heads put 89--100\% of their attention on the preceding token.
In every program, the induction heads match layer-0 MLP queries to keys from a previous-token head
without using position. Mean induction head layers are 4.2 for MLPs only, 5.7 for
full transfer, 6.9 for blocks, 8.2 for C4 only, and 9.0 for random tokens.

On C4, ablating one head at a time by replacing its output with its mean assigns
only 1--5\% of the total loss increase across heads to the five strongest induction
heads. Since several heads copy in parallel, these individual ablations do not
measure the effect of removing the circuit as a whole.

\paragraph{Subject--verb agreement.}
For comparison, we also decompile the agreement circuit in all 15 runs at C4
steps~250, 500, and~1{,}000 using the four templates in \cref{app:hparams-eval}.
\Cref{tab:ppt-matrix} summarizes the 45 programs. At step~1{,}000,
12 of 15 programs use the output of a head above layer~0 to compute a later head's keys.
In 10 of those 12, at least one such connection feeds a head that assigns at least half
its attention to the subject of the upcoming verb. Across the 15 programs, nine contain a head that scores positions using MLP
features and a constant query, then supplies keys to a later head.

The knockout results provide a separate check in the original models. Redirecting the subject
head's attention to position~0 changes verb preferences in all 15 runs.

\begin{table}[htbp]
\centering
\caption{Formation of the agreement circuit across seeds 0--2 in each training condition.
At each C4 step, K-comp. counts runs in which a head above layer~0
supplies keys to a later head. Attn. counts runs in which a head assigns at least half its
attention to the subject of the upcoming verb in the pruned circuit. We count the two criteria separately.}
\label{tab:ppt-matrix}
\footnotesize
\setlength{\tabcolsep}{3pt}
\begin{tabular}{lcccccc}
\toprule
 & \multicolumn{2}{c}{step 250} & \multicolumn{2}{c}{step 500} & \multicolumn{2}{c}{step 1{,}000} \\
\cmidrule(lr){2-3}\cmidrule(lr){4-5}\cmidrule(lr){6-7}
Training condition & K-comp. & Attn. & K-comp. & Attn. & K-comp. & Attn. \\
\midrule
C4 only & 0/3 & 0/3 & 2/3 & 3/3 & 2/3 & 3/3 \\
Shuffle-Dyck, full transfer & 0/3 & 0/3 & 3/3 & 1/3 & 3/3 & 3/3 \\
random tokens & 0/3 & 0/3 & 3/3 & 1/3 & 3/3 & 2/3 \\
Shuffle-Dyck, MLPs only & 0/3 & 0/3 & 2/3 & 3/3 & 2/3 & 2/3 \\
Shuffle-Dyck, blocks & 1/3 & 0/3 & 3/3 & 3/3 & 2/3 & 3/3 \\
\midrule
total & 1/15 & 0/15 & 13/15 & 11/15 & 12/15 & 13/15 \\
\bottomrule
\end{tabular}
\end{table}

\subsection{Skill-it on LEGO}
\label{app:lego}

Each sequence consists of \texttt{<bos> Input:}, five shuffled clauses of five tokens each
(including a comma or final period), then \texttt{Output:} and the query variable followed by
\texttt{= val} and the answer. Draw five independent fair bits and five distinct letters from
the 26 lowercase letters. The root copies a literal bit. Each subsequent variable copies its
parent if their bits agree and negates it otherwise. In each batch, sample the five depth counts
from a multinomial and generate examples in depth order. Use NumPy's \texttt{default\_rng}
with seed $s$ for training and $10{,}000+s$ for 512 fixed evaluation examples per depth.
We train for 30{,}000 steps with loss on every token after \texttt{<bos>} and decay only weights
of rank at least two. In \pdeclink{/blob/main/configs/mix/lego.yaml}{\texttt{configs/mix/lego.yaml}} override \texttt{steps} and set
\texttt{loss\_on=all}.

ERM assigns each depth probability $1/5$. For Skill-it let $A$ be the identity with
$A_{1,0}=A_{1,2}=A_{1,3}=0.5$ (zero-based). Initialize $w=\mathrm{softmax}(0.5A\mathbf{1})$.
Every 100 steps, measure answer-token loss and accuracy separately at each depth. Every 1{,}000
steps, replace $w$ by $\mathrm{softmax}(0.5A\sum_{j=0}^2 L_{t-100j})$, where $L_t$ is the
five-vector of evaluation losses at step $t$.

We save step~0 and 40 rounded, geometrically spaced steps from 10 through 30{,}000.
For formation, we use step~0 and all saved steps from 494 onward (22 scheduled checkpoints).
ERM seed~3 stops at step~28{,}700 and lacks the step~30{,}000 checkpoint, leaving 439
measurements across the 20 runs. Its accuracy transition at step~18{,}100 is observed before
termination. The final ERM mean and SEM therefore use nine seeds; all other plotted points use ten.
At each, draw four batches of 128 prompts with uniform depths from \pdeclink{/blob/main/pdec/mix/skills.py}{\texttt{SynthTask}}
with seed~4242 and \texttt{heldout=True}, which adds 7919 to the seed. For each head we average
the mass on the queried clause within each nonroot depth and then across depths. Take the maximum
over all 24 heads or sum the four heads in zero-based layer~3. Compare the first crossings of
0.50 and 0.90, respectively, counting a missing crossing as later than any observed one.

\subsection{OLMix in natural-language pretraining}
\label{app:repro}

Models train from random initialization on five DataDecide domains \citep{magnusson2025datadecide}: arXiv, C4,
Open-Web-Math, Reddit, and StackExchange. OLMo checkpoints use the \texttt{allenai/DataDecide-c4-150M} configuration
and are converted losslessly to Llama format for decompilation. We use the train and evaluation
shard lists in \pdeclink{/tree/main/configs/olmix/data-mixes}{\texttt{configs/olmix/data-mixes/}}. ERM samples domains uniformly ($0.2$ each).
Both architectures use the following OLMix probabilities, fit on 20 proxy models of 20M parameters.
\begin{center}
\footnotesize
\setlength{\tabcolsep}{4pt}
\begin{tabular}{lrrr}
\toprule
Domain & Seed 42 & Seed 43 & Seed 44 \\
\midrule
arXiv & 0.23634139079159228 & 0.21245705064155376 & 0.23717948473755254 \\
C4 & 0.3005765665816413 & 0.34999414398982864 & 0.3018642880637682 \\
Open-Web-Math & 0.002227215226253347 & 0.0035020981734502172 & 0.004047387352834992 \\
Reddit & 0.21626327427459455 & 0.16913197454070245 & 0.19766385558719532 \\
StackExchange & 0.24459155307078237 & 0.2649147325720227 & 0.2592449841685736 \\
\bottomrule
\end{tabular}
\end{center}
We save 31 checkpoints, starting at steps $0, 64, 128, 256, 512$, then every 1k steps
through 10k and every 2.5k steps through 50k. We measure head importance $a_h$ and subject attention
$m_h$ at 13 checkpoints from step~512 to step~50k
($\{512, 1\text{k}, 2\text{k}, 3\text{k}, 4\text{k}, 5\text{k}, 6\text{k}, 8\text{k}, 10\text{k}, 15\text{k},
20\text{k}, 30\text{k}, 50\text{k}\}$).

\paragraph{Metric definitions and robustness checks for \cref{sec:olmix}.}
We average agreement accuracy over the four templates in \cref{app:hparams-eval} and three
BLiMP agreement paradigms \citep{warstadt2020blimp}, weighting each of the seven equally.
Use both polarities of every SVA test row with a start token and no context. For BLiMP, take
the first 200 pairs per paradigm and compare summed next-token log probabilities of the two
full sentences without a start token, counting ties as incorrect. For perplexity, take the first
64 consecutive 1{,}024-token windows per domain.

We weight each head's attention to the subject by its contribution to agreement.
For each head $h$ in the original model, $m_h$ is the attention it assigns to positions
marked by the agreement controller predicate. To compute $S = \sum_h a_h m_h$,
we measure each head's importance $a_h$ on the four SVA templates
without preceding context. For the first 256 examples per template, replace the head's output
before projection by its mean over valid positions and examples of that template. Average the
signed drops in correct-minus-incorrect logit difference across templates, then clip at zero.
For $m_h$, average over 256 prompts per template with 0--3 context sentences (seed~99), then
over templates. The subject share is $S/\sum_h a_h$. To compare head indices across mixtures, compute
the Pearson correlation of the 144 signed drops within each seed pair, then average over seeds.
Across runs, the single most important head carries between 19\% and 52\%
of total agreement importance.

\begin{figure}[htbp]
\centering
\includegraphics[width=\linewidth]{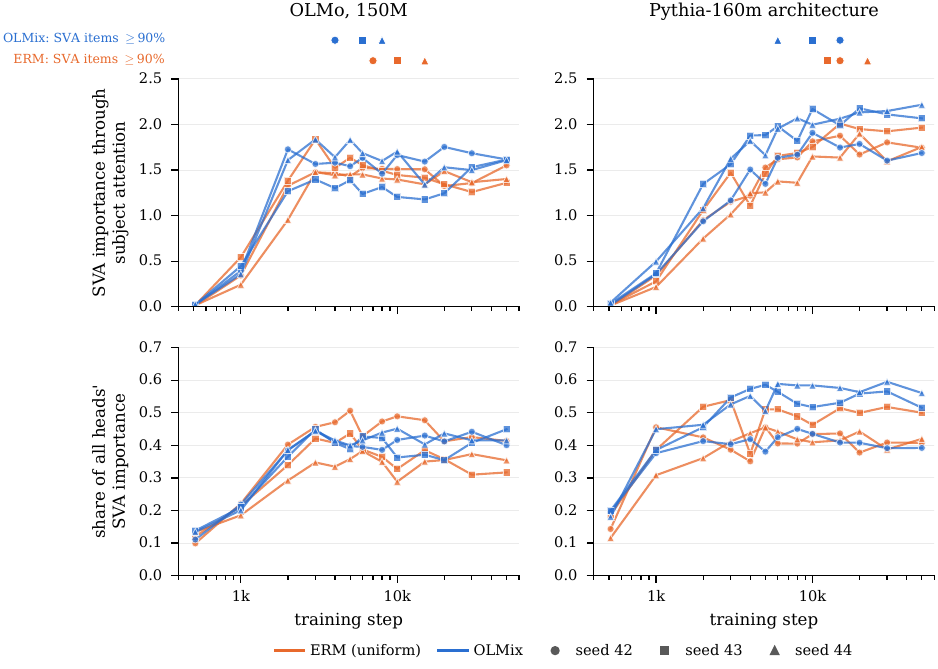}
\caption{\textbf{Models rely on subject attention earlier under OLMix.}
The top row shows subject attention weighted by each head's contribution to agreement, $S$.
The bottom row shows $S$ as a share of total agreement importance.
Markers show the first checkpoint at which agreement accuracy reaches 90\% and stays
at or above 87\% at all later checkpoints.}
\label{fig:olmix-form}
\end{figure}

Under OLMix, $S$ rises earlier in both architectures (\cref{fig:olmix-form}). In Pythia,
OLMix leads at every checkpoint we examine and reaches ERM's step-10k value at step~4k.
In OLMo at step~2k, $S$ is 1.54 under
OLMix and 1.22 under ERM. By step~50k, the weighted average $S/\sum_h a_h$ is 0.36
under ERM and 0.42 under OLMix in OLMo. In Pythia, the corresponding averages are
0.44 and 0.49.

To check whether the difference in context affects the timing comparison, we recomputed
$a_h$ with 0--3 context sentences on the same prompts as $m_h$. We covered all 12 runs and 17 checkpoints,
including steps 256, 7k, 9k, and 12.5k. From step~2k onward, the two estimates of $a_h$ correlate at
$r=0.92$--$0.98$ in OLMo and $0.990$--$0.997$ in Pythia models. OLMix retains its lead in both
architectures. In OLMo at step~2k, $S_{\text{matched}}$ is $1.58$ under OLMix and $1.26$ under ERM.
In Pythia models at step~4k, the scores are $1.82$ and $1.22$, respectively. The OLMix score
already exceeds ERM's step-10k score of $1.72$.

\begin{figure}[htbp]
\centering
\includegraphics[width=\linewidth]{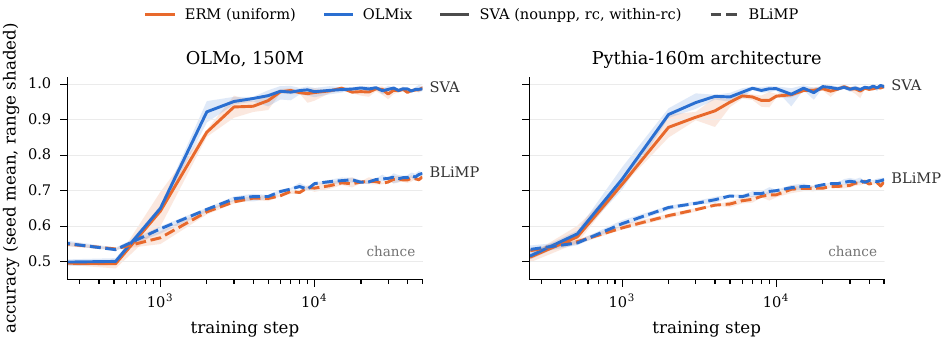}
\caption{\textbf{Accuracy rises earlier under OLMix in both architectures.}
SVA covers three templates with an intervening noun. BLiMP covers all evaluated paradigms.
Lines show means across seeds 42--44 and shading shows the range.}
\label{fig:olmix-behaviour}
\end{figure}

\Cref{fig:olmix-behaviour,fig:olmix-form} show the behavioral curves and per-run circuit-formation
trajectories for \cref{sec:olmix}. \Cref{tab:olmix-programs,tab:olmix-s4344} report the decompiled
programs for seeds 42--44.

\clearpage
\begin{table}[htbp]
\centering
\caption{Decompiled agreement programs under ERM and OLMix for seed~42 (\cref{sec:olmix}).
Accuracy is the fraction of the original model's choices the program reproduces. Subject head: the head
that assigns the most attention to the subject of the upcoming verb, reported as ``(pruned graph / original model)''. K-comp.: a query-free
head feeding the subject head's keys, where present---either a content-salience head (\texttt{k=mlp}) in both
Pythia step-2k programs, or a purely positional head (\sel{bias}{bias}{rot}, marked $^\dagger$) in OLMo OLMix
step~2k and Pythia OLMix step~5k. The knockout columns report the fraction of verb choices that
change when we knock out the subject head alone or all heads in the circuit. We take the larger fraction
across the prepositional-phrase and relative-clause templates. At
step~5k the OLMo OLMix program also has a second subject head, L8H1 (0.53 / 0.90, knockout 0.14), which becomes the sole
subject head at step~50k. By then, both mixtures use fewer edges and the early K-composition
connections have disappeared.}
\label{tab:olmix-programs}
\small
\setlength{\tabcolsep}{4pt}
\begin{tabular}{llrcclcc}
\toprule
 & & & & & subject head & & knockout \\
architecture & mixture & step & accuracy & edges & (graph / model) & K-comp. & (subject / all) \\
\midrule
OLMo & ERM & 2k & 0.964 & 34 & L8H3 (0.70 / 0.84) & -- & 0.30 / 0.30 \\
 & & 5k & 0.986 & 25 & L8H3 (0.81 / 0.86) & -- & 0.32 / 0.40 \\
 & & 50k & 0.988 & 17 & L8H3 (0.77 / 0.86) & -- & 0.22 / 0.40 \\
 & OLMix & 2k & 0.972 & 46 & L7H4 (0.70 / 0.67) & L5H11$^\dagger$ & 0.07 / 0.26 \\
 & & 5k & 0.977 & 26 & L7H4 (0.75 / 0.68) & -- & 0.06 / 0.44 \\
 & & 50k & 0.981 & 12 & L8H1 (0.81 / 0.87) & -- & 0.11 / 0.33 \\
\midrule
Pythia & ERM & 2k & 0.958 & 13 & L9H2 (0.57 / 0.58) & L6H6 & 0.26 / 0.31 \\
 & & 5k & 0.971 & 11 & L9H2 (0.80 / 0.74) & -- & 0.34 / 0.38 \\
 & & 50k & 0.981 & 10 & L9H2 (0.82 / 0.71) & -- & 0.35 / 0.34 \\
 & OLMix & 2k & 0.957 & 10 & L8H6 (0.67 / 0.39) & L6H6 & 0.13 / 0.30 \\
 & & 5k & 0.969 & 13 & L8H6 (0.67 / 0.42) & L6H10$^\dagger$ & 0.20 / 0.40 \\
 & & 50k & 0.984 & 7 & L8H6 (0.81 / 0.55) & -- & 0.11 / 0.29 \\
\bottomrule
\end{tabular}
\end{table}

\begin{table}[htbp]
\centering
\caption{Replication of \cref{tab:olmix-programs} for seeds 43 and 44. Each entry shows step~2k $\to$ step~50k.
All 16 programs reproduce at least 95.2\% of the original model's choices. K-comp.\ (2k): query-free head feeding the subject
head's keys at step~2k---content salience (\texttt{k=mlp}) in Pythia ERM, and purely positional
(\sel{bias}{bias}{rot}, marked $^\dagger$) in OLMo seed~43 ERM; K-composition vanishes in all 12 runs (seeds 42--44) by
step~50k. KO (full) gives the fraction of choices on \texttt{sva\_all} that change when we knock out the subject head in the original model.
Pythia runs preserve the same top subject head across steps and across mixtures (seeds 43--44), whereas OLMo
frequently reallocates the role to different heads.}
\label{tab:olmix-s4344}
\scriptsize
\setlength{\tabcolsep}{3.5pt}
\begin{tabular}{lllrcclc}
\toprule
arch. & seed & mix & accuracy & edges & subject head (graph/model) & K-comp.\ (2k) & KO (full) \\
\midrule
OLMo & 43 & ERM & .952 $\to$ .988 & 40 $\to$ 12 & L7H0 (.75/.82) $\to$ L7H0 (.83/.47) & L6H1$^\dagger$ & .10 $\to$ .03 \\
 & & OLMix & .980 $\to$ .984 & 37 $\to$ 19 & L8H10 (.81/.76) $\to$ L10H11 (.81/.92) & -- & .02 $\to$ .03 \\
 & 44 & ERM & .958 $\to$ .991 & 40 $\to$ 11 & L7H3 (.65/.72) $\to$ L7H9 (.82/.77) & -- & .04 $\to$ .05 \\
 & & OLMix & .975 $\to$ .986 & 39 $\to$ 17 & L7H1 (.76/.64) $\to$ L9H2 (.81/.63) & -- & .03 $\to$ .03 \\
\midrule
Pythia & 43 & ERM & .957 $\to$ .988 & 28 $\to$ 7 & L10H11 (.67/.78) $\to$ L10H11 (.76/.87) & L7H4 & .19 $\to$ .18 \\
 & & OLMix & .981 $\to$ .994 & 14 $\to$ 8 & L10H11 (.66/.75) $\to$ L10H11 (.74/.88) & -- & .14 $\to$ .18 \\
 & 44 & ERM & .956 $\to$ .983 & 11 $\to$ 12 & L10H2 (.62/.71) $\to$ L10H2 (.67/.88) & L4H6 & .11 $\to$ .07 \\
 & & OLMix & .962 $\to$ .992 & 12 $\to$ 7 & L10H2 (.64/.70) $\to$ L10H2 (.84/.90) & -- & .10 $\to$ .09 \\
\bottomrule
\end{tabular}
\end{table}

\clearpage
\section{Model scale experiments and additional results}
\label{app:scale}

\Cref{tab:hparams-pythia} lists the five Pythia \texttt{step143000} checkpoints analyzed in \cref{sec:pythia}; all share
the GPT-NeoX architecture (parallel residual, LayerNorm, GELU, 25\% RoPE with $\theta=10{,}000$, vocabulary size
50{,}304).

\begin{table}[htbp]
\centering
\caption{Pythia checkpoints (\texttt{step143000}) used in the model-scale study (\cref{sec:pythia}). We develop predicates on
160m, 410m, and 1b, then freeze them before testing them directly in the unpruned 70m and 1.4b models.
Only after testing do we decompile the two held-out models on \texttt{sva\_all}$^*$.}
\label{tab:hparams-pythia}
\footnotesize
\setlength{\tabcolsep}{5pt}
\begin{tabular}{llccccc}
\toprule
model & role & layers & heads & $d_{\text{model}}$ & $d_{\text{mlp}}$ & Pass-1 norm \\
\midrule
Pythia-70m & held-out & 6 & 8 & 512 & 2{,}048 & linear$^*$ \\
Pythia-160m & dev & 12 & 12 & 768 & 3{,}072 & linear \\
Pythia-410m & dev & 24 & 16 & 1{,}024 & 4{,}096 & real \\
Pythia-1b & dev & 16 & 8 & 2{,}048 & 8{,}192 & real \\
Pythia-1.4b & held-out & 24 & 16 & 2{,}048 & 8{,}192 & real$^*$ \\
\bottomrule
\end{tabular}
\end{table}

\paragraph{Compute.}
Experiments ran on an academic SLURM cluster using single NVIDIA L40S (48\,GB), A100 (80\,GB), and H100 (80\,GB) GPUs.
Three-pass pruning of one 150M--160M checkpoint takes roughly 10--25 minutes on a single GPU; 410m and 1b checkpoints
take roughly 30--60 minutes. Original-model concept scans and predicate substitution tests require only forward passes
and complete in a few minutes per checkpoint.

\subsection{Testing predicates across model sizes}
\label{app:scale-tests}

To find candidates at a held-out size, we group each head's attention at the prediction position
by key type. In priority order these are the start token, main subject, subject of the most recent
relative clause, query itself, previous token, other nouns, and remaining positions. Average these profiles
within each of the four SVA templates, three BLiMP agreement tasks and two anaphor tasks.
Remove start-token mass and renormalize. Rank candidates by mean total variation distance
to the development heads across tasks and sizes, then inspect attention to the predicate targets
and fitted weights, including splits by answer. Layer depth is not a matching criterion.

We use the following held-out heads, in order of previous token, latest person, main subject,
and agreement controller. At 70m these are \texttt{L2H1}, \texttt{L2H3}, \texttt{L3H4}, and \texttt{L5H5}.
At 1.4b they are \texttt{L1H11}, \texttt{L5H6}, \texttt{L10H12}, and \texttt{L22H9}.
These are representative heads, rather than the only candidates tested. The broader
predicate audit also includes \texttt{L19H3} at 410m and \texttt{L19H1} at 1.4b; these
controllers pass all seven SVA tasks, whereas \texttt{L22H11} and \texttt{L22H9}, respectively,
do not. The latest-person head used in the 410m depth and TV comparisons is \texttt{L10H1};
\texttt{L5H9} is an additional candidate in the predicate audit.

We evaluate the four predicates on the SVA templates and BLiMP agreement, anaphor, and
determiner--noun paradigms \citep{warstadt2020blimp} listed in \cref{app:hparams-eval}.
We test each predicate using the criteria in \cref{sec:programs}.
\begin{itemize}
  \item \texttt{prev\_token} meets both criteria on all 12 tasks at all 5 sizes. In the held-out models,
  it matches \texttt{L2H1} at 70m and \texttt{L1H11} at 1.4b, where knocking out the head changes
  up to 18\% of choices.
  \item The agreement controller predicate meets both criteria on all 7 SVA tasks at 4/5 sizes. At 70m, it
  passes 5/7, failing on \texttt{sva\_rc} and the BLiMP distractor task.
  \item Both \texttt{attend\_latest\_person} and \texttt{attend\_main\_subject} fail on some tasks.
  For example, replacing the 70m latest-person head changes 3.9\% of choices on the
  relative-clause template. We therefore also compare these heads directly across sizes.
\end{itemize}

\paragraph{Robustness to weight fitting and tokenization.}
We count a head--predicate pair as passing if it meets both criteria on every task in
its group. We use all 12 tasks for the previous token, the seven agreement tasks for the
agreement controller, and those seven plus the two anaphor tasks for the other predicates.
The 45 pairs in the sweep include seven tests of an additional predicate for the most
recent subject. Fitting on seed~1234 and evaluating on seed~4242 leaves 44/45 decisions
unchanged, whether fitting uses the training or held-out split.
Fitting one shared weight pair on pooled \texttt{sva\_all} and applying it
to every evaluation task leaves 38/45 decisions unchanged with held-out fitting and 39/45
with training-split fitting. These counts exclude the whole-word predicate variants below.
We still find a previous-token head passing all 12 tasks at each size and an agreement
controller passing all 7 SVA tasks at four of the five sizes.

Merging nouns split into multiple BPE tokens improves the overlap between the positions selected by
the controller and its predicate across sizes. At 70m, intersection-over-union rises from $0.59$ to
$0.93$ on \texttt{sva\_within\_rc}. Substitution cost falls from $0.129$ to $0.082$ on the BLiMP
distractor task and remains above the tolerance on \texttt{sva\_rc} at $0.059$.
Thus tokenization accounts for some of the mismatch at 70m, but both costs still exceed our $0.02$
tolerance. The previous-token rule transfers across the full range of sizes. The agreement controller rule
leaves some of the smallest model's choices unexplained.

\subsection{Comparing heads across model sizes}
\label{app:scale-heads}

We measure relative depth as $\ell/(L-1)$ for zero-based layer $\ell$ in a model with $L$ layers.
We identify roles from attention and substitution on the same prompts before comparing depths.
A role can recur even when the predicate fails on a task, and several heads can play one role.

The \drasp{} terms for a head can differ across sizes and even across
tasks at one size. Pruning can split a score across \texttt{\textquotesingle{}rot\textquotesingle} and
\texttt{\textquotesingle{}pass\textquotesingle}, drop weak terms, or retain a different MLP that supplies equivalent
features. We compare the heads in three ways.
\begin{itemize}
  \item \textbf{Rewritten terms.} Compare heads in programs for the same task at different sizes.
  Treat MLP~0 as an embedding, group other MLPs by thirds of relative depth, and label upstream
  heads by role or, if unassigned, depth third. Weight each term by the standard deviation of
  its score contribution across query--key positions. Merge \texttt{rot} and \texttt{pass} terms
  only when both their query and key sources match. For example, the first two terms of
  \texttt{L6H3} in \cref{fig:pipeline} share a key source but have different queries, so they remain
  separate. Sum the weights of merged terms, normalize each head's weights to sum to one, and divide the sum
  of coordinatewise minima by the sum of maxima (one for two empty sets). For controls, replace
  both heads by non-role heads within 0.10 of their respective depths, pooling candidates over
  the nine shared programs at each size and averaging over eligible pairs.
  For previous-token heads, this raises magnitude-weighted term similarity across sizes from $0.58$
  to $0.91$, compared with $0.26$ for random heads at comparable depths. For latest-person heads,
  we absorb a query-dependent term into the corresponding constant-query term when both
  have the same key source. Dropping terms below 10\% of the total magnitude then gives
  similarity $0.78$.
  The corresponding control score is $0.51$.
  \item \textbf{Positional profiles.} For \sel{bias}{bias}{rot}, standardize the mean scores at
  query--key offsets 0--11 and compute Pearson correlations between profiles. Controls must
  contain the same type of term.
  Previous-token heads peak at offset~1 and their scores correlate at $0.98$ across sizes, compared with
  $0.79$ for controls. Latest-person heads give similar scores to the five most recent positions, then
  assign lower scores with distance. Their scores correlate at $0.87$, compared with $0.36$ for controls.
  \item \textbf{Attention in the original model.} Use identical token IDs for four batches of
  16 held-out prompts per task (seed~4242), pooling the SVA templates into one of nine tasks.
  For each query row from 1 through $T-2$ in a length-$T$ sequence including the answer,
  compute $\tfrac12\sum_j |P_j-Q_j|$ over keys, including position~0. Average over rows and
  then tasks. For controls keep the first head fixed and average over every non-role head
  within 0.10 of the second head's relative depth (\cref{fig:pythia}, right).

  In order of increasing development size, the previous-token heads are \texttt{L1H2}, \texttt{L5H2},
  and \texttt{L3H5}. Their TV distances range from $0.18$ to $0.42$, compared with
  $0.62$--$0.70$ for controls. The latest-person
  heads \texttt{L5H8}, \texttt{L10H1}, and \texttt{L9H6} rank first in five of six directions and
  fourth in the sixth, taking the median rank across the nine tasks in each direction. For latest-person heads, the
  ranges are $0.28$--$0.36$ and $0.53$--$0.59$, respectively. For main-subject heads, TV distance
  ranges from $0.16$ to $0.38$, compared with $0.27$--$0.44$ for controls. The closest match
  is between 410m and 1b ($0.16$), despite the two heads reading different MLPs.

  We also find matches on all 9 tasks evaluated at the held-out sizes. \texttt{1.4b:L1H11} matches
  every other size, with TV distances of $0.09$--$0.31$ versus $0.62$--$0.78$ for controls.
  \texttt{1.4b:L5H6} matches 160m and 410m at distances of $0.33$ and $0.23$, respectively, compared
  with $0.58$ and $0.54$ for controls. \texttt{70m:L2H1} matches 160m at a distance of $0.29$.
\end{itemize}
The latest-person heads share a five-position window and an optional MLP key term after rewriting.
They also attend to similar positions in the original models, much more so than random heads at
comparable depths. These results suggest that our Python rule gives an incomplete description of a
computation the models share. For the previous-token heads, both tests agree. The predicate transfers
at every size, and the programs reduce to a query-free selector at offset~1.

For agreement controllers, we compare \texttt{L11H11} at 160m and
\texttt{L22H11} at 410m, averaging distances to the two 1b controllers
(\texttt{L15H2} and \texttt{L15H7}) for each comparison with 1b. TV distance is $0.29$
between 410m and 1b, but $0.74$ between 160m and 410m and $0.72$ between 160m and 1b.

\paragraph{Decompiling the held-out models.}
Finally, with all rules still fixed, we decompile both held-out models on \texttt{sva\_all}.
At 70m, the 10-edge and 44-edge circuits reproduce 96.4\% and 96.3\% of the model's
choices, respectively. Only the 44-edge circuit retains all four heads listed in
\cref{app:scale-tests}. At 1.4b, the 38-edge and 100-edge circuits reproduce 94.7\%
and 97.2\% of the model's choices, respectively.

The previous-token heads \texttt{70m:L2H1} and \texttt{1.4b:L1H11} both use
\sel{bias}{bias}{rot} in the 44-edge and 38-edge circuits, respectively.
These circuits also share a term, \sel{bias}{mlp}{pass}, that serves different roles.
It appears in the latest-person head \texttt{70m:L2H3} and the main-subject head
\texttt{1.4b:L10H12}. The latter head has no surviving selector terms in the 100-edge circuit.

\clearpage
\section{An end-to-end program}
\label{app:program}

We trace the LEGO Skill-it model at step~30{,}000 in seed~1 from its pruned circuit to a Python
program (\cref{sec:programs,sec:lego}). We first show the Python program built from heads whose roles
we verified, then the 65-edge \drasp{} circuit from Pass~3 in \cref{tab:programs}. Two examples show
when the Python program can answer a query and when it abstains.

\paragraph{Verified one-hop Python program.}
Each LEGO prompt lists five variable assignments followed by a query in the format
\texttt{<bos> Input: <5 clauses> . Output: <query> = val}. If \texttt{Output:} is at index \texttt{q},
the model predicts a binary value at position \texttt{q + 3}. In layers~0--3, heads whose roles we
verified parse each clause, detect the root constant, copy the query variable to the answer position,
and look up its clause. This suffices for depths~0, 1, and~4, which account for 61.6\% of prompts.
The program agrees with the original model on every prompt it answers. At depths~2 and~3 it returns
\texttt{None}. These queries require multiple hops, and we have yet to verify how \texttt{L4H2}
and the MLPs \texttt{m4} and \texttt{m5} perform them. Inline comments identify the corresponding
heads in the \drasp{} listing below.
\begin{lstlisting}
def parse_clauses(tokens):
    q = tokens.index("Output:")
    return {tokens[i]: (tokens[i + 2], tokens[i + 3]) for i in range(2, q, 5)}

def predict(tokens):
    q = tokens.index("Output:")
    clauses = parse_clauses(tokens)            # letter -> (modifier, argument)
    query = tokens[q + 1]                      # L2H2: query letter at the answer
    root = 0 if any(a == "0" for _, a in clauses.values()) else 1   # L0H1 / L3H2
    mod, parent = clauses[query]               # L3H1: own clause's modifier and argument
    if parent in ("0", "1"):                   # depth 0: copy the constant
        return int(parent)
    if clauses.get(parent, ("", ""))[1] in ("0", "1"):   # depth 1: parent is the root
        return root ^ (mod == "not")
    if all(a != query for _, a in clauses.values()):    # leaf: every `not` is on the path
        return (root + sum(m == "not" for m, _ in clauses.values())) % 2   # L0H3
    return None                                # depths 2-3 need L4H2 + MLP-4/5: abstain
\end{lstlisting}

In \cref{sec:lego}, we use \texttt{attend\_queried\_argument} as a shorthand for
\pdeclink{/blob/main/programs/lego_skillit_step30k/semantics.py}{\texttt{LC.hop(0, "arg")}} in the Skill-it program.
The zero in \pdeclink{/blob/main/pdec/mix/lego_concepts.py}{\texttt{LC.hop}} means we select the argument
of the queried variable's own clause before following any references.

\paragraph{Underlying \drasp{} implementation.}
Below is the exact 65-edge Pass-3 \drasp{} program extracted from the same checkpoint, grouped by layer. Each
\texttt{select(q=..., k=..., part=...)} line is one surviving bilinear query--key term (\texttt{\textquotesingle{}rot\textquotesingle} for
offset-dependent rotary dimensions and \texttt{\textquotesingle{}pass\textquotesingle} for content-only unrotated dimensions).
Each \texttt{aggregate(s=..., v=...)} averages the values in \texttt{v} using the attention weights computed
from the summed selector \texttt{s}. We treat MLPs \texttt{m1}--\texttt{m5} as single units.
We trace the Python operations above to the following layers.
\begin{itemize}
  \item \textbf{Layer 0 (\texttt{L0H1}--\texttt{L0H3}, \texttt{m1}):} \texttt{L0H1} (\texttt{a1}) detects whether
  the prompt contains \texttt{0} (encoding \texttt{root}); \texttt{L0H2} (\texttt{a2}) copies each clause's modifier
  onto its argument token; \texttt{L0H3} (\texttt{a3}) attends over \texttt{not}/\texttt{val} tokens to measure the
  prompt-wide share of \texttt{not}s.
  \item \textbf{Layer 1 (\texttt{L1H0/1/3}):} positional selectors (\texttt{q=bias, k=bias, \textquotesingle{}rot\textquotesingle}) aggregate
  \texttt{m1} into \texttt{a4}--\texttt{a6}, writing each clause's left-hand letter onto its argument token
  (\texttt{parse\_clauses}).
  \item \textbf{Layer 2 (\texttt{L2H1/2/3}):} positional selectors aggregate \texttt{m1} into \texttt{a7}--\texttt{a9},
  copying the query variable after \texttt{Output:} onto the answer position (\texttt{query = tokens[q + 1]}).
  \item \textbf{Layer 3 (\texttt{L3H0}--\texttt{L3H2}):} \texttt{L3H0} (\texttt{s16}--\texttt{s21}) and
  \texttt{L3H1} (\texttt{s25}--\texttt{s27}) match the query-letter streams (\texttt{q=a7/a8/a9}) against the
  clause-letter streams (\texttt{k=a4/a5/a6}) via position-independent (\texttt{\textquotesingle{}pass\textquotesingle}) terms, aggregating the
  matched clause's modifier (\texttt{v=a2}) and argument (\texttt{v=m1})---the one-hop lookup
  \texttt{mod, parent = clauses[query]}. \texttt{L3H2} (\texttt{a15}--\texttt{a20}) reads the root clause's constant.
  \item \textbf{Layers 4--5 (\texttt{L4H2}, \texttt{m4}, \texttt{m5}):} the remaining 32 terms (\texttt{s34}--\texttt{s65})
  and late MLPs resolve multi-hop paths at depths~2--3, where the one-hop program abstains.
\end{itemize}

\begin{lstlisting}
# Layer 0: root detector (L0H1), clause modifier (L0H2), prompt not-share (L0H3), m1
s1 = select(q=token, k=token, part='rot')                             # L0H1
s2 = select(q=token, k=token, part='pass')                            # L0H1
s3 = select(q=token, k=bias, part='pass')                             # L0H1
s4 = select(q=bias, k=token, part='pass')                             # L0H1
s5 = select(q=bias, k=bias, part='pass')                              # L0H1
a1 = aggregate(s=s1+s2+s3+s4+s5, v=token)                             # L0H1
s6 = select(q=bias, k=token, part='rot')                              # L0H2
a2 = aggregate(s=s6, v=token)                                         # L0H2
s7 = select(q=bias, k=token, part='rot')                              # L0H3
s8 = select(q=bias, k=token, part='pass')                             # L0H3
a3 = aggregate(s=s7+s8, v=token)                                      # L0H3
m1 = mlp(token)                                                       # L0 mlp

# Layer 1: clause-letter binding onto argument tokens (L1H0/1/3), m2
s9 = select(q=bias, k=bias, part='rot');    a4 = aggregate(s=s9, v=m1)      # L1H0
s10 = select(q=bias, k=bias, part='rot');   a5 = aggregate(s=s10, v=m1)     # L1H1
s11 = select(q=bias, k=bias, part='rot')                                    # L1H3
s12 = select(q=bias, k=bias, part='pass');  a6 = aggregate(s=s11+s12, v=m1) # L1H3
m2 = mlp(a1, a3)                                                            # L1 mlp

# Layer 2: query-letter copy to answer position (L2H1/2/3), m3
s13 = select(q=bias, k=bias, part='rot');   a7 = aggregate(s=s13, v=m1)     # L2H1
s14 = select(q=bias, k=bias, part='rot');   a8 = aggregate(s=s14, v=m1)     # L2H2
s15 = select(q=bias, k=bias, part='rot');   a9 = aggregate(s=s15, v=m1)     # L2H3
m3 = mlp(a3, m2)                                                            # L2 mlp

# Layer 3: own-clause lookup (L3H0, L3H1) and root-clause reader (L3H2)
s16 = select(q=a7, k=a5, part='pass');      s17 = select(q=a7, k=a6, part='pass')    # L3H0
s18 = select(q=a8, k=a4, part='pass');      s19 = select(q=a8, k=a5, part='pass')    # L3H0
s20 = select(q=a8, k=a6, part='pass');      s21 = select(q=a9, k=a4, part='pass')    # L3H0
s22 = select(q=m1, k=m1, part='pass');      s23 = select(q=bias, k=a2, part='pass')  # L3H0
s24 = select(q=bias, k=bias, part='pass')                                            # L3H0
a10 = aggregate(s=s16+s17+s18+s19+s20+s21+s22+s23+s24, v=a2)                         # L3H0
a11 = aggregate(s=s16+s17+s18+s19+s20+s21+s22+s23+s24, v=m1)                         # L3H0
s25 = select(q=a8, k=a4, part='pass');      s26 = select(q=a8, k=a5, part='pass')    # L3H1
s27 = select(q=a8, k=a6, part='pass');      s28 = select(q=m1, k=m1, part='pass')    # L3H1
s29 = select(q=bias, k=m1, part='pass');  s30 = select(q=bias, k=bias, part='pass')  # L3H1
a12 = aggregate(s=s25+s26+s27+s28+s29+s30, v=a2)                                     # L3H1
a13 = aggregate(s=s25+s26+s27+s28+s29+s30, v=m1)                                     # L3H1
a14 = aggregate(s=s25+s26+s27+s28+s29+s30, v=bias)                                   # L3H1
s31 = select(q=bias, k=a2, part='pass');    s32 = select(q=bias, k=m1, part='pass')  # L3H2
s33 = select(q=bias, k=bias, part='rot')                                             # L3H2
a15 = aggregate(s=s31+s32+s33, v=a4);       a16 = aggregate(s=s31+s32+s33, v=a5)     # L3H2
a17 = aggregate(s=s31+s32+s33, v=a6);       a18 = aggregate(s=s31+s32+s33, v=a7)     # L3H2
a19 = aggregate(s=s31+s32+s33, v=a8);       a20 = aggregate(s=s31+s32+s33, v=m1)     # L3H2

# Layers 4-5: unverified multi-hop walk (L4H2: 32 terms) and readout MLPs (m4, m5)
s34 = select(q=a7, k=a13, part='pass');     s35 = select(q=a7, k=m1, part='pass')    # L4H2
s36 = select(q=a8, k=a11, part='pass');     s37 = select(q=a8, k=a13, part='pass')   # L4H2
s38 = select(q=a8, k=m1, part='pass');      s39 = select(q=a9, k=a13, part='pass')   # L4H2
s40 = select(q=a9, k=m1, part='pass');      s41 = select(q=a11, k=a11, part='pass')  # L4H2
s42 = select(q=a11, k=a13, part='pass');    s43 = select(q=a11, k=a15, part='pass')  # L4H2
s44 = select(q=a11, k=a16, part='pass');    s45 = select(q=a11, k=a17, part='pass')  # L4H2
s46 = select(q=a13, k=a15, part='pass');    s47 = select(q=a13, k=a16, part='pass')  # L4H2
s48 = select(q=a13, k=a17, part='pass');    s49 = select(q=a13, k=a18, part='pass')  # L4H2
s50 = select(q=a13, k=a19, part='pass');    s51 = select(q=a15, k=a11, part='pass')  # L4H2
s52 = select(q=a15, k=a15, part='pass');    s53 = select(q=a15, k=a20, part='pass')  # L4H2
s54 = select(q=a16, k=a13, part='pass');    s55 = select(q=a16, k=a16, part='pass')  # L4H2
s56 = select(q=a16, k=a20, part='pass');    s57 = select(q=a17, k=a17, part='pass')  # L4H2
s58 = select(q=a17, k=a20, part='pass');    s59 = select(q=a18, k=a20, part='pass')  # L4H2
s60 = select(q=a19, k=a20, part='pass');    s61 = select(q=bias, k=a11, part='pass') # L4H2
s62 = select(q=bias, k=a13, part='pass');   s63 = select(q=bias, k=a14, part='pass') # L4H2
s64 = select(q=bias, k=bias, part='rot'); s65 = select(q=bias, k=bias, part='pass')  # L4H2
s_L4H2 = (s34+s35+s36+s37+s38+s39+s40+s41+s42+s43+s44+s45+s46+s47+s48+s49
         +s50+s51+s52+s53+s54+s55+s56+s57+s58+s59+s60+s61+s62+s63+s64+s65)
a21 = aggregate(s=s_L4H2, v=a1);            a22 = aggregate(s=s_L4H2, v=bias)        # L4H2
m4 = mlp(a1, a3, a11, a12, a13, m2, m3)                                              # L4 mlp
m5 = mlp(a1, a3, a10, a11, a12, a21, a22, m2, m3, m4)                                # L5 mlp
logits1 = proj_to_vocab(m4);  logits2 = proj_to_vocab(m5);  logits3 = proj_to_vocab(bias)
prediction = softmax(logits1 + logits2 + logits3)
\end{lstlisting}

\paragraph{Worked examples.}
We trace the program on two five-clause prompts from the LEGO task (\cref{sec:lego}).
The first shows how the program handles a depth-1 query and how it can also answer a query about
the last variable in the chain. The second shows why counting all the negations gives the wrong
answer at depth~2.

Example 1 (answered: depth~1 with negation). Consider the prompt:
\begin{quote}\raggedright\ttfamily\footnotesize
<bos> Input: u = val 1 , j = val e , n = not j , e = not u , k = val n . Output: e = val
\end{quote}
The underlying assignment chain is $u{=}1 \to e{=}\neg u\,(0) \to j{=}e\,(0) \to n{=}\neg j\,(1) \to k{=}n\,(1)$.
\begin{enumerate}
  \item \texttt{parse\_clauses} (\texttt{L1H0/1/3}) maps each clause's variable to its modifier and argument:
  \texttt{\textquotesingle{}u\textquotesingle:(\textquotesingle{}val\textquotesingle,\textquotesingle{}1\textquotesingle)}, \texttt{\textquotesingle{}j\textquotesingle:(\textquotesingle{}val\textquotesingle,\textquotesingle{}e\textquotesingle)}, \texttt{\textquotesingle{}n\textquotesingle:(\textquotesingle{}not\textquotesingle,\textquotesingle{}j\textquotesingle)}, \texttt{\textquotesingle{}e\textquotesingle:(\textquotesingle{}not\textquotesingle,\textquotesingle{}u\textquotesingle)},
  \texttt{\textquotesingle{}k\textquotesingle:(\textquotesingle{}val\textquotesingle,\textquotesingle{}n\textquotesingle)}.
  \item \texttt{query = tokens[q + 1]} (\texttt{L2H2}, \texttt{a8}) copies \texttt{\textquotesingle{}e\textquotesingle} to the answer position.
  \item \texttt{root} (\texttt{L0H1}/\texttt{L3H2}) checks for \texttt{\textquotesingle{}0\textquotesingle} among arguments; finding only \texttt{\textquotesingle{}1\textquotesingle}
  (in \texttt{u = val 1}), it sets \texttt{root = 1}.
  \item \texttt{mod, parent = clauses[\textquotesingle{}e\textquotesingle]} (\texttt{L3H1}, matching \texttt{q=a8} against \texttt{k=a4/a5/a6} via
  \texttt{s25}--\texttt{s27}) attends to clause \texttt{e = not u} and retrieves \texttt{mod = \textquotesingle{}not\textquotesingle} (\texttt{v=a2})
  and \texttt{parent = \textquotesingle{}u\textquotesingle} (\texttt{v=m1}).
  \item Since \texttt{parent = \textquotesingle{}u\textquotesingle} is not a constant (not depth~0) while \texttt{clauses[\textquotesingle{}u\textquotesingle][1] == \textquotesingle{}1\textquotesingle} (depth~1),
  the second branch fires and returns \texttt{root \^{} (mod == \textquotesingle{}not\textquotesingle) = 1 \^{} 1 = 0} (token \texttt{\textquotesingle{}0\textquotesingle}), matching
  the model. If the same chain instead queries the leaf \texttt{Output: k = val} (depth~4), the first two branches
  miss, \texttt{all(a != \textquotesingle{}k\textquotesingle{} ...)} holds, and the third branch (\texttt{L0H3}, counting both \texttt{not}s in the
  prompt) returns \texttt{(1 + 2) \% 2 = 1} (token \texttt{\textquotesingle{}1\textquotesingle}), again matching the model.
\end{enumerate}

Example 2 (abstained: depth~2, held-out evaluation prompt). Consider the prompt:
\begin{quote}\raggedright\ttfamily\footnotesize
<bos> Input: q = val l , l = val 1 , b = not q , y = not g , g = val b . Output: b = val
\end{quote}
The underlying chain is $l{=}1 \to q{=}l\,(1) \to b{=}\neg q\,(0) \to g{=}b\,(0) \to y{=}\neg g\,(1)$.
\begin{enumerate}
  \item \texttt{parse\_clauses} yields \texttt{\textquotesingle{}q\textquotesingle:(\textquotesingle{}val\textquotesingle,\textquotesingle{}l\textquotesingle)}, \texttt{\textquotesingle{}l\textquotesingle:(\textquotesingle{}val\textquotesingle,\textquotesingle{}1\textquotesingle)},
  \texttt{\textquotesingle{}b\textquotesingle:(\textquotesingle{}not\textquotesingle,\textquotesingle{}q\textquotesingle)}, \texttt{\textquotesingle{}y\textquotesingle:(\textquotesingle{}not\textquotesingle,\textquotesingle{}g\textquotesingle)}, \texttt{\textquotesingle{}g\textquotesingle:(\textquotesingle{}val\textquotesingle,\textquotesingle{}b\textquotesingle)};
  \texttt{L2H2} reads \texttt{query = \textquotesingle{}b\textquotesingle}, and \texttt{L0H1}/\texttt{L3H2} read \texttt{root = 1} (from \texttt{l = val 1}).
  \item \texttt{L3H1} resolves one hop from \texttt{\textquotesingle{}b\textquotesingle}, returning \texttt{mod = \textquotesingle{}not\textquotesingle} and \texttt{parent = \textquotesingle{}q\textquotesingle}.
  \item All three verified branches fail: \texttt{parent = \textquotesingle{}q\textquotesingle} is not a constant (not depth~0),
  \texttt{clauses[\textquotesingle{}q\textquotesingle][1] = \textquotesingle{}l\textquotesingle} is not a constant (not depth~1), and \texttt{\textquotesingle{}b\textquotesingle} appears as the argument of
  \texttt{g = val b} (not a leaf). The one-hop program therefore returns \texttt{None}.
  \item Counting both negations in the prompt (\texttt{b = not q} and \texttt{y = not g}) would give
  the wrong answer, \texttt{(1 + 2) \% 2 = 1}. Only one negation lies on the path $b \to q \to l$,
  giving \texttt{(1 + 1) \% 2 = 0}. The model correctly predicts \texttt{\textquotesingle{}0\textquotesingle},
  but we have yet to verify how \texttt{L4H2}, \texttt{m4}, and \texttt{m5} compute this answer.
\end{enumerate}

\end{document}